%% file: main.tex
\documentclass[journal]{IEEEtran}
\usepackage{amsmath,amsfonts}
\usepackage{algorithmic}
\usepackage{algorithm}
\usepackage{array}
\usepackage{booktabs}
\usepackage{tabularx}
\usepackage[caption=false,font=footnotesize,labelfont=rm,textfont=rm]{subfig}
\usepackage{textcomp}
\usepackage{stfloats}
\usepackage{url}
\usepackage{verbatim}
\usepackage{graphicx}
\usepackage{cite}
\usepackage{enumitem}
\usepackage{multirow}
\usepackage{mathrsfs}
\usepackage[dvipsnames]{xcolor}

\newcommand{\bftab}[1]{{\fontseries{b}\selectfont#1}}
\newcommand{\tabincell}[2]{\begin{tabular}{@{}#1@{}}#2\end{tabular}}
\newcommand{\etal}{\textit{et al}.}
\newcommand{\ie}{\textit{i.e.}}
\newcommand{\eg}{\textit{e.g.}}

\newcommand{\vs}{\textit{v.s.}}

\newcommand{\RED}[1]{\textcolor{BrickRed}{#1}}
\newcommand{\BLUE}[1]{\textcolor{NavyBlue}{#1}}
\newcommand{\GREEN}[1]{\textcolor{OliveGreen}{#1}}

\begin{document}
	
	\title{OpenAnimals: On the Transferability of Visual Re-Identification from Humans to Animals}
	
	\author{Saihui~Hou, Qiannan~Guo, Zeyu~Li, Jiabao~Du, Yongzhen~Huang
	\thanks{Saihui Hou,  Qiannan Guo, Zeyu Li, and Jiabao Du are with School of Artificial Intelligence, Beijing Normal University, Beijing 100875, China. (Email: housaihui@bnu.edu.cn, guoqiannan@mail.bnu.edu.cn, zeyuli@mail.bnu.edu.cn,  dujiabao2025@mail.bnu.edu.cn)}
	\thanks{Yongzhen Huang is with School of Artificial Intelligence, Beijing Normal University, Beijing 100875, China and also with Watrix Technology Limited Co. Ltd, Beijing 100088, China. (Email: huangyongzhen@bnu.edu.cn)}
}


\maketitle 

\begin{abstract}
This paper studies animal re-identification (Re-ID), an emerging problem closely related to person Re-ID but significantly more challenging due to the diversity of species and the large variations in environment and pose.
To facilitate research in this domain, we introduce OpenAnimals, a flexible and extensible codebase tailored for animal Re-ID.
Built on OpenAnimals, we conduct a comprehensive revisiting study of representative person Re-ID methods, including BoT, AGW, SBS, and MGN, and evaluate their transferability on animal Re-ID benchmarks such as HyenaID, LeopardID, SeaTurtleID, and WhaleSharkID.
Our results show that while some techniques transfer reasonably well, many do not, highlighting substantial differences between the two tasks.
Motivated by these findings, we propose ARBase++, a strong \textbf{Base} model for \textbf{A}nimal \textbf{R}e-identification that consolidates insights from extensive experiments into an efficient and reproducible baseline.
Extensive experiments under unified domain-specific and cross-domain protocols show that ARBase++ consistently outperforms representative person Re-ID baselines and provides a strong, efficient reference model for future animal Re-ID research.
Code will be available at \url{https://github.com/hshustc/OpenAnimals}.
\end{abstract}


\input{1_introduction}

\input{2_related_work}

\input{3_approach}
\input{4_experiments}

\input{5_conclusion}

\input{main.bbl}
\end{document}

%% file: 1_introduction.tex

\section{Introduction}
\label{sec:intro}

Analogous to person re-identification (Re-ID)~\cite{ye2021deep}, computer vision-based animal re-identification aims to \emph{recognize individual animals within a specific species}.
Owing to its non-invasive nature and the potential for automated recognition, animal Re-ID holds significant promise for wildlife research and conservation, including population monitoring, behavioral studies, and the protection of endangered species~\cite{papafitsoros2021social,schofield2022more,vidal2021perspectives}.
In practice, the growing availability of camera-trap, drone, and underwater imagery further motivates the development of reliable animal Re-ID systems that can operate under diverse, real-world conditions.

\begin{figure}
  \centering
\subfloat[HyenaID\label{fig:HyenaID}]{
  \includegraphics[width=0.46\linewidth]{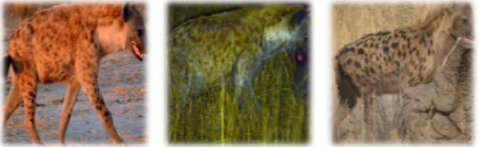}
}
\hfill
\subfloat[LeopardID\label{fig:LeopardID}]{
  \includegraphics[width=0.46\linewidth]{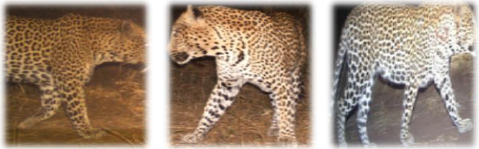}
}
\hfill
\subfloat[SeaTurtleID\label{fig:SeaTurtleID}]{
  \includegraphics[width=0.46\linewidth]{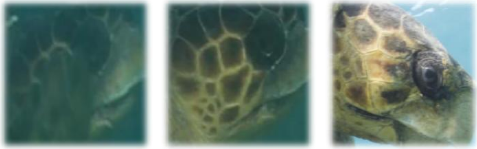}
}
\hfill
\subfloat[WhaleSharkID\label{fig:WhaleSharkID}]{
  \includegraphics[width=0.46\linewidth]{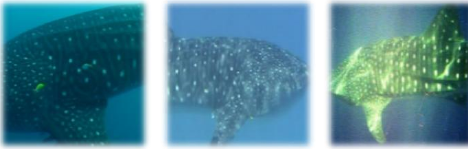}
}
\hfill
  \caption{Illustration of various species.
  For each species, the first two samples depict the same individual, while the third sample corresponds to a different individual.}
  \label{fig:species}
\vspace{-3ex}
\end{figure}

In the computer vision community, re-identification has been predominantly studied for people~\cite{zheng2015scalable,wei2018person,ristani2016performance,zheng2017unlabeled} and vehicles~\cite{lou2019large,liu2016deep,liu2017provid}.
While person Re-ID shares conceptual similarities with animal Re-ID, several important differences limit the direct transfer of human-oriented designs, including but not limited to the following aspects:

\begin{itemize}
    \item \emph{Species Diversity}:
    Unlike person Re-ID, which considers only humans, animal Re-ID must accommodate a wide range of species, such as hyenas~\cite{HyenaID}, leopards~\cite{LeopardID}, sea turtles~\cite{SeaTurtuleID}, and whale sharks~\cite{WhaleSharkID}.
    As illustrated in Fig.~\ref{fig:species}, different species exhibit distinct identity cues, suggesting that designs effective for humans may not transfer uniformly across species.

    \item \emph{Environmental Variability}:
    The habitats and imaging conditions of different species vary dramatically across space and time.
    For instance, some species are observed in grasslands~\cite{HyenaID,LeopardID}, while others are photographed underwater~\cite{SeaTurtuleID,WhaleSharkID}.
    In contrast, person Re-ID datasets are typically collected in urban environments with comparatively more consistent conditions.
    Such habitat-dependent appearance shifts and imaging variations often introduce pronounced domain gaps, making generalization a central challenge.

    \item \emph{Pose Variability}:
    Common poses and viewpoints are highly species-specific.
    For example, quadrupedal locomotion in hyenas and leopards~\cite{HyenaID,LeopardID} differs markedly from bipedal walking in humans, while swimming behaviors in marine species (\eg, sea turtles and whale sharks)~\cite{SeaTurtuleID,WhaleSharkID} introduce further complexities.
    These pose and viewpoint changes can substantially alter which identity regions are visible, increasing intra-class variation and complicating robust feature learning.

    \item \emph{Data Availability}:
    Due to the inherent difficulty of data collection and annotation in the wild, animal Re-ID datasets are often limited in scale~\cite{HyenaID,LeopardID,SeaTurtuleID,WhaleSharkID}.
    This scarcity not only makes models more prone to overfitting but also renders empirical conclusions more sensitive to training randomness, calling for rigorous and statistically reliable evaluations.
\end{itemize}

Based on these observations, a natural and critical question arises:
\textbf{\emph{Can the substantial research efforts and methodologies developed for person Re-ID be effectively generalized to animal Re-ID across diverse species and environments?}}
Addressing this question requires not only comparing methods in a unified framework, but also evaluating them under protocols that better reflect the domain shifts commonly encountered in wildlife deployment.

In this work, we aim to answer the question above.
First, we develop a flexible and extensible PyTorch codebase for animal Re-ID, named \textbf{OpenAnimals}.
OpenAnimals is designed with two key principles:
\begin{enumerate}[label=(\arabic*)]
\item \emph{Compatibility with Person Re-identification}:
OpenAnimals is compatible with representative person Re-ID methods, enabling controlled comparisons and facilitating the evaluation of human-oriented designs when applied to diverse animal species.
\item \emph{Support for Multiple Species}:
OpenAnimals supports Re-ID across various species (\eg, hyenas~\cite{HyenaID}, leopards~\cite{LeopardID}, sea turtles~\cite{SeaTurtuleID}, and whale sharks~\cite{WhaleSharkID}) within a unified framework.
\end{enumerate}
Leveraging OpenAnimals, we systematically diagnose the transferability of several representative person Re-ID methods, including BoT~\cite{luo2019strong}, AGW~\cite{ye2021deep}, SBS~\cite{he2023fastreid}, and MGN~\cite{wang2018learning}, together with their key design components on animal Re-ID benchmarks.
We observe phenomena that deviate from prior conclusions in the person Re-ID literature, highlighting the practical gaps between the two tasks and motivating more careful animal Re-ID evaluation.

Building on these observations, we consolidate the empirically reliable findings into a strong base model for animal Re-ID, denoted as \textbf{ARBase++}.
We systematically examine the Re-ID pipeline by decomposing it into modular stages, namely \emph{Data}, \emph{Backbone}, \emph{Head}, \emph{Loss}, and \emph{Training/Testing}.
For each stage, we adopt conceptually simple yet empirically effective choices to construct ARBase++.
Without relying on complex modifications, ARBase++ achieves highly competitive performance across multiple animal benchmarks, providing a solid foundation for future research.
For example, on HyenaID~\cite{HyenaID} and WhaleSharkID~\cite{WhaleSharkID}, ARBase++ outperforms the best representative person Re-ID baselines by 21.2\% and 13.8\% rank-1 accuracy, respectively.

\begin{figure}[t]
	\centering
	\includegraphics[width=1.0\linewidth]{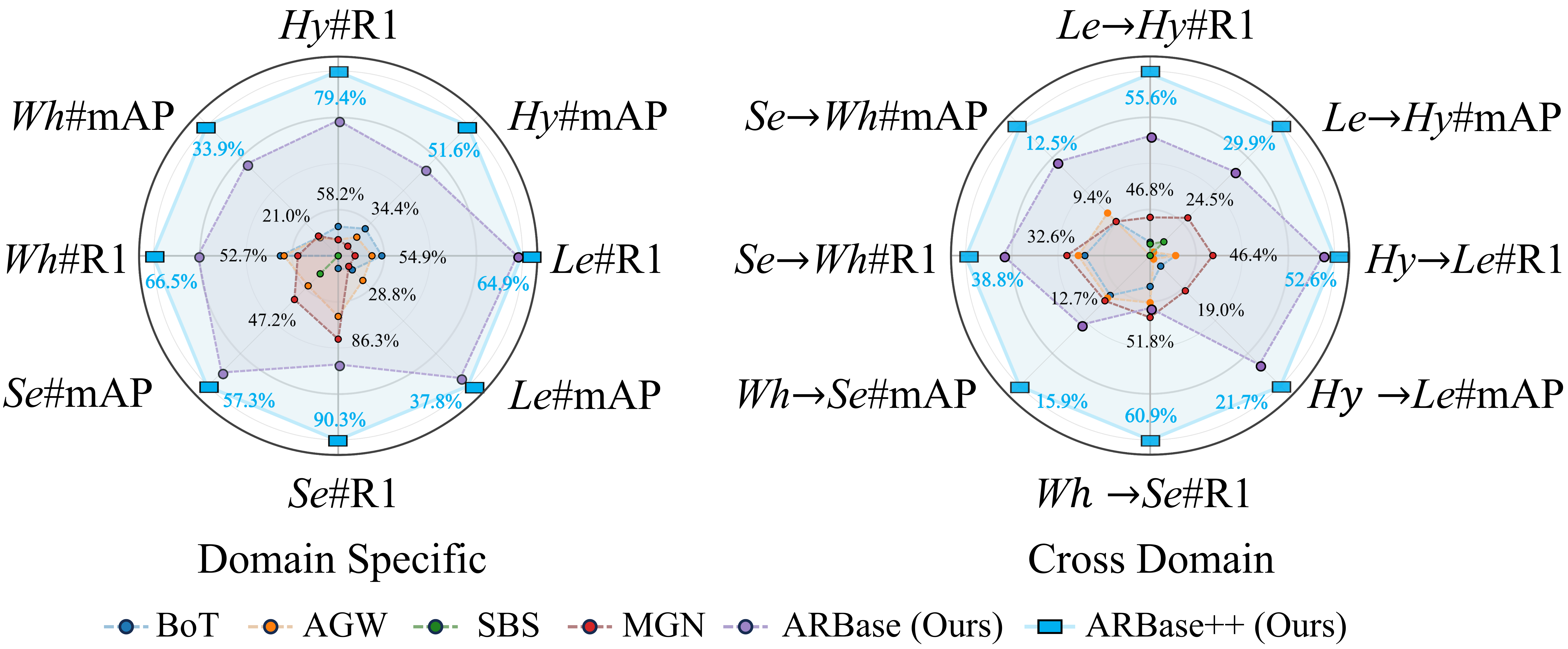}
\caption{
ARBase and ARBase++ show strong performance on both domain-specific and cross-domain benchmarks under our unified evaluation protocols.
\emph{R1} denotes \emph{Rank-1 Accuracy}, and \emph{mAP} denotes \emph{mean Average Precision}.
\emph{Hy}, \emph{Le}, \emph{Se}, and \emph{Wh} denote HyenaID, LeopardID, SeaTurtleID, and WhaleSharkID, respectively.
}
	\label{fig:radar}
\vspace{-3ex}
\end{figure}

In summary, the main contributions of this work are fourfold:
\begin{enumerate}[label=(\arabic*)]
\item We present \textbf{OpenAnimals} as an open-source infrastructure for animal Re-ID rather than a simple dataset loader.
It provides unified animal Re-ID protocols, dataset splits, person Re-ID method adaptation, cross-domain evaluation, three-seed reporting, configuration files, and benchmark scripts within a single framework.
%
\item We provide a controlled and statistically reliable transferability diagnosis of representative person Re-ID designs in the context of animal Re-ID, identifying which components remain stable and which become unreliable under species and domain shifts.
\item We consolidate the diagnostic findings into an efficient, reproducible, and extensible strong baseline, \textbf{ARBase++}.
Compared with the original ARBase, ARBase++ adopts a more compact design that reduces parameters and FLOPs while maintaining or improving performance across multiple benchmarks.
\item We summarize empirical guidance for animal Re-ID: square input resolution, BNNeck, last-stride modification, IBN, and multi-granularity features tend to be useful, whereas Random Erasing, AutoAug, and some complex person Re-ID tricks show unstable transferability.
%
\end{enumerate}

Compared with our preliminary conference version~\cite{hou2025openanimals}, this manuscript provides a more complete and statistically reliable study in the following aspects:
\begin{itemize}
    \item \textbf{Statistically Reliable Evaluation.} We repeat each experimental setting with three random seeds and report the average results with standard deviations, making the empirical conclusions more reproducible.
    \item \textbf{Cross-domain Evaluation.} We add cross-domain protocols to examine how representative person Re-ID designs and ARBase++ generalize under species and environmental shifts.
    \item \textbf{More Efficient Baseline.} We refine ARBase into ARBase++ by adopting a more compact design that improves the accuracy--efficiency trade-off.
    \item \textbf{More Detailed Empirical Analysis.} We provide more detailed ablation and discussion to clarify which design choices transfer reliably to animal Re-ID and which ones show unstable behavior.
\end{itemize}

%% file: 2_related_work.tex

\section{Related Work}
\label{sec:related}

\subsection{Person Re-Identification}
Person re-identification (Re-ID) has been extensively studied as a retrieval problem across multiple camera views.
The objective is to accurately identify a person-of-interest either at different times within the same camera or across different cameras.
Following the comprehensive survey by Ye \etal~\cite{ye2021deep}, and incorporating recent advancements, the literature on person Re-ID can be broadly grouped into four categories.

\begin{itemize}
    \item \emph{Global Feature-Based Methods}:
    These approaches aim to extract a single global feature vector to represent the entire person image.
    Early works in this category leverage deep learning models originally developed for image classification~\cite{zheng2017person,wang2016joint,qian2017multi} and adapt them to person retrieval by training on large-scale person datasets.

    \item \emph{Local Feature-Based Methods}:
    Building upon global features, these methods learn fine-grained, part-level representations to capture more detailed and robust identity cues.
    Body parts are typically detected or segmented using techniques such as human parsing~\cite{guo2019beyond}, pose estimation~\cite{su2017pose}, or simple horizontal partitioning strategies~\cite{sun2018beyond}.

    \item \emph{Auxiliary Feature-Based Methods}:
    These approaches enhance global and local representations by incorporating additional semantic information, such as camera viewpoints~\cite{liu2019view}, clothing attributes~\cite{su2016deep,lin2019improving}, and hairstyle cues~\cite{tay2019aanet}.
    This category also includes methods that employ generative models to augment training data, thereby improving robustness and generalization~\cite{zheng2017unlabeled,liu2018pose,qian2018pose,zhong2018camera,zheng2019joint}.

    \item \emph{Video-Based Methods}:
    Extending beyond still images, these methods exploit spatiotemporal information in video sequences to enhance re-identification performance.
    Key challenges include capturing temporal dynamics effectively~\cite{zang2022multidirection,gu2020appearance,hou2021bicnet,wang2021pyramid}, mitigating noisy or outlier frames~\cite{li2018diversity,subramaniam2019co}, and handling variable-length sequences~\cite{fu2019sta,li2019global}.
\end{itemize}

%
Recent works exploring text-driven~\cite{qin2024noisy,zuo2024ufinebench}, multimodal~\cite{guo2024lidar,ren2024implicit}, and lifelong learning~\cite{cui2024learning,xu2024distribution} paradigms for person Re-ID are beyond the scope of this study.
Nevertheless, the extensive progress in person Re-ID provides a strong methodological foundation for advancing animal re-identification.

\subsection{Animal Re-Identification}
Despite its importance for biological and ecological studies, research on animal re-identification has lagged behind that of person Re-ID.
Our work is motivated by the need to narrow this gap and provide reproducible empirical guidance for animal Re-ID.
Existing approaches can be roughly categorized into two groups:

\begin{itemize}
    \item \emph{Hand-Crafted Feature-Based Methods}:
    Traditional visual descriptors, such as SIFT~\cite{lowe2004distinctive} and SURF~\cite{bay2006surf}, were widely used in early animal Re-ID systems, including WildID~\cite{bolger2012computer} and HotSpotter~\cite{crall2013hotspotter}.
    While effective to some extent, hand-crafted features are limited in representation capacity and often struggle to scale to large and diverse datasets~\cite{krizhevsky2012imagenet,he2016deep}.

    \item \emph{Deep Learning-Based Methods}:
    More recent approaches leverage deep models for feature extraction and representation learning in animal Re-ID.
    Many studies adapt architectures from face recognition or person Re-ID with minimal modifications.
    For example, standard backbones trained with Triplet loss~\cite{hermans2017defense} or ArcFace loss~\cite{deng2019arcface} are used in~\cite{vcermak2024wildlifedatasets} to identify individuals across multiple species.
    In addition, part-based models guided by pose information have been explored for species-specific recognition, such as tigers in~\cite{ATRW}.
    Some works also employ pre-trained foundation models (\eg, CLIP~\cite{radford2021learning} and DINOv2~\cite{oquab2023dinov2}) to extract robust features for animal re-identification.
    More recently, ReID-AW~\cite{jiao2023toward} studies the general problem of re-identifying arbitrary animals and constructs a large-scale cross-species setting for learning generic wildlife representations.
\end{itemize}

While these efforts provide valuable initial insights, more comprehensive analyses and task-aware designs are still required to address the unique challenges of animal Re-ID.
Different from ReID-AW, which emphasizes generic animal Re-ID and general-purpose wildlife representation learning, our study focuses on a controlled and reproducible analysis of how representative person Re-ID designs transfer to animal Re-ID, and consolidates the reliable findings into a practical baseline.

%% file: 3_approach.tex

\begin{figure}[t]
	\centering
	\includegraphics[width=0.9\linewidth]{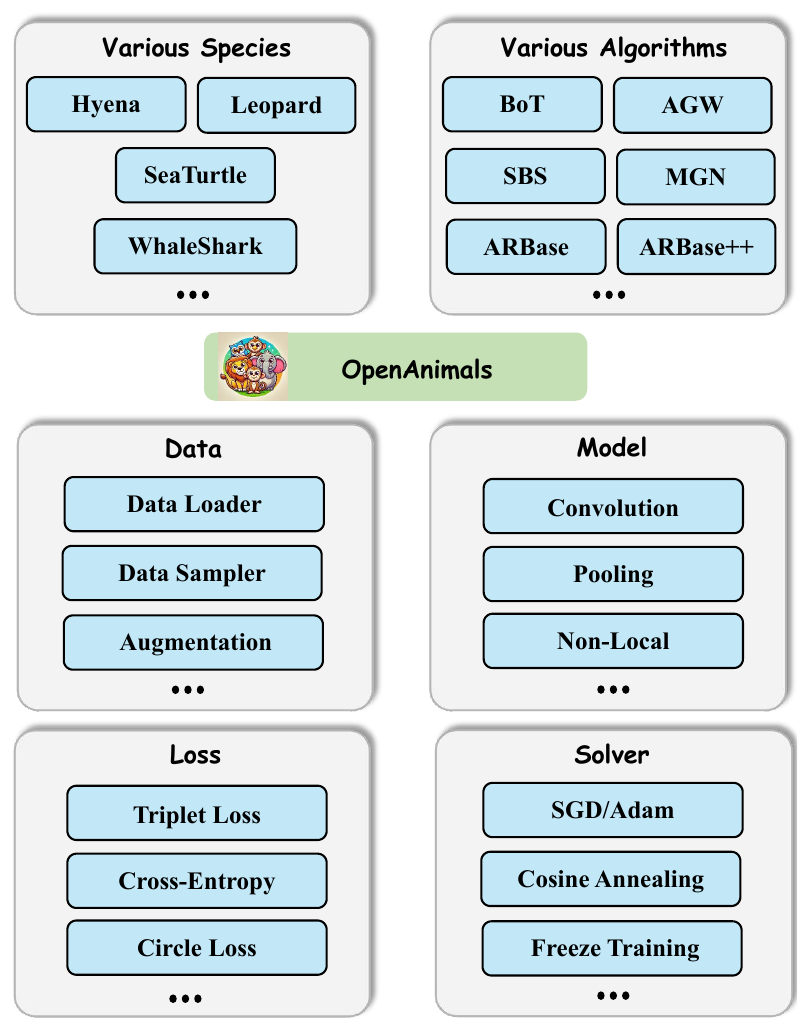}
	\caption{
    Main modules in OpenAnimals.
    It provides a unified workflow for animal Re-ID, including dataset organization, open-set split construction, query/gallery generation, person Re-ID method adaptation, model training, domain-specific and cross-domain evaluation, and benchmark reporting.
    These modules allow different animal species and representative Re-ID methods to be evaluated under the same controlled and reproducible protocol.
	}
	\label{fig:openanimals_modules}
\vspace{-3ex}
\end{figure}

\section{Our Approach}
\label{sec:approach}
Through a comprehensive comparison with person re-identification, we identify three key challenges that must be addressed to enable effective animal re-identification:

\begin{enumerate}[label=(\arabic*)]
    \item \textbf{Lack of a Flexible Codebase for Animal Re-ID:}
    There is a critical need for an animal-oriented Re-ID codebase that can integrate specialized algorithms and facilitate rigorous ablation studies.
    Such a codebase would serve as foundational infrastructure for researchers to develop and evaluate new methods in this emerging field.

    \item \textbf{Unclear Generalization from Person Re-ID:}
    It remains unclear which techniques that have proven successful for person Re-ID can be reliably generalized to animal Re-ID.
    This uncertainty hinders the principled transfer of existing designs to wildlife scenarios.

    \item \textbf{Necessity of a Strong Base Model for Animal Re-ID:}
    There is a pressing need for a robust baseline that performs well across diverse species.
    Such a model would provide a solid starting point for subsequent research and enable fair, reproducible comparisons.
\end{enumerate}

Our work is driven by the motivation to address these challenges.
In the following sections, we first introduce \textbf{OpenAnimals}, a flexible and extensible codebase designed specifically for animal re-identification.
Next, we revisit and evaluate key designs from representative person Re-ID methods in the context of animal Re-ID.
Finally, we present \textbf{ARBase++}, a strong base model that consolidates the transferable findings into an efficient and reproducible foundation for future research.

\begin{table*}[!tbp]
\setlength\tabcolsep{8pt} 
	\caption{
	Revisiting core designs in BoT~\cite{luo2019strong} for animals.
    The \RED{red} (\GREEN{green}) mean results are \RED{lower} (\GREEN{higher}) than the references.
    \emph{R1} for \emph{Rank-1 Accuracy}, \emph{mAP} for \emph{mean Average Precision}.
	}
	\label{tab:revisit_BoT}
	\begin{center}
		\resizebox{0.95\linewidth}{!}{%
			\begin{tabular}{>{\centering\arraybackslash}p{5cm}|cc|cc|cc|cc}
    		\toprule
    		\multirow{2}{*}{\tabincell{c}{Method (\emph{Domain Specific})}}
            & \multicolumn{2}{c|}{\tabincell{c}{HyenaID}}
            & \multicolumn{2}{c|}{\tabincell{c}{LeopardID}}
            & \multicolumn{2}{c|}{\tabincell{c}{SeaTurtleID}}
            & \multicolumn{2}{c}{\tabincell{c}{WhaleSharkID}} \\
    		& R1 & mAP & R1 & mAP & R1 & mAP & R1 & mAP \\
    		\midrule
BoT~\cite{luo2019strong} & 58.2$_{\pm0.4}$ & 34.4$_{\pm0.8}$ & 54.9$_{\pm0.0}$ & 27.9$_{\pm0.2}$ & 83.5$_{\pm0.4}$ & 42.1$_{\pm0.7}$ & 52.7$_{\pm0.6}$ & 20.9$_{\pm0.0}$ \\
\emph{w/o Random Erasing} & \GREEN{58.6$_{\pm0.0}$} & \GREEN{35.4$_{\pm0.5}$} & \RED{54.2$_{\pm1.6}$} & \RED{27.3$_{\pm0.8}$} & \GREEN{83.9$_{\pm0.3}$} & \GREEN{44.5$_{\pm0.6}$} & \RED{49.2$_{\pm1.2}$} & \RED{19.9$_{\pm0.3}$} \\
\emph{w/o Label Smoothing} & \RED{53.2$_{\pm2.4}$} & \RED{30.6$_{\pm0.5}$} & \RED{54.2$_{\pm1.7}$} & \GREEN{28.3$_{\pm0.8}$} & \RED{79.1$_{\pm1.6}$} & \RED{39.0$_{\pm0.8}$} & \RED{50.1$_{\pm0.8}$} & \RED{19.7$_{\pm0.1}$} \\
\emph{w/o Last Stride} & \RED{54.1$_{\pm2.3}$} & \RED{32.3$_{\pm0.6}$} & \RED{52.9$_{\pm0.6}$} & \RED{27.2$_{\pm0.1}$} & \RED{80.0$_{\pm1.3}$} & \RED{39.1$_{\pm0.5}$} & \RED{49.7$_{\pm1.6}$} & \RED{18.9$_{\pm0.3}$} \\
\emph{w/o BNNeck} & \RED{52.9$_{\pm1.3}$} & \RED{32.1$_{\pm0.5}$} & \RED{51.6$_{\pm2.3}$} & \RED{26.6$_{\pm1.0}$} & \RED{76.0$_{\pm1.0}$} & \RED{36.0$_{\pm0.2}$} & \RED{43.7$_{\pm1.1}$} & \RED{17.6$_{\pm0.5}$} \\
    		\midrule
    		\multirow{2}{*}{\tabincell{c}{Method (\emph{Cross Domain})}}
            & \multicolumn{2}{c|}{\tabincell{c}{LeopardID\\$\rightarrow$HyenaID}}
            & \multicolumn{2}{c|}{\tabincell{c}{HyenaID\\$\rightarrow$LeopardID}}
            & \multicolumn{2}{c|}{\tabincell{c}{WhaleSharkID\\$\rightarrow$SeaTurtleID}} & \multicolumn{2}{c}{\tabincell{c}{SeaTurtleID\\$\rightarrow$WhaleSharkID}} \\
    		& R1 & mAP & R1 & mAP & R1 & mAP & R1 & mAP \\
            \midrule
BoT~\cite{luo2019strong} & 45.3$_{\pm0.9}$ & 22.3$_{\pm0.3}$ & 44.5$_{\pm1.6}$ & 18.3$_{\pm0.4}$ & 49.5$_{\pm1.5}$ & 12.5$_{\pm0.1}$ & 31.5$_{\pm1.3}$ & 9.1$_{\pm0.6}$ \\
\emph{w/o Random Erasing} & \RED{45.2$_{\pm1.2}$} & \GREEN{22.4$_{\pm0.3}$} & \RED{43.8$_{\pm1.5}$} & \RED{17.6$_{\pm0.3}$} & \GREEN{49.9$_{\pm0.7}$} & \GREEN{12.8$_{\pm0.2}$} & \RED{30.5$_{\pm1.2}$} & \RED{8.9$_{\pm0.3}$} \\
\emph{w/o Label Smoothing} & \RED{43.5$_{\pm2.0}$} & \RED{21.8$_{\pm0.7}$} & \RED{42.5$_{\pm0.7}$} & \RED{16.4$_{\pm0.1}$} & \RED{42.7$_{\pm2.1}$} & \RED{10.6$_{\pm0.4}$} & \RED{29.4$_{\pm0.4}$} & \RED{8.6$_{\pm0.1}$} \\
\emph{w/o Last Stride} & \RED{42.9$_{\pm1.3}$} & \RED{21.3$_{\pm0.3}$} & \RED{43.3$_{\pm1.2}$} & \RED{17.8$_{\pm0.5}$} & \RED{44.4$_{\pm1.0}$} & \RED{11.3$_{\pm0.2}$} & \RED{27.7$_{\pm0.6}$} & \RED{8.4$_{\pm0.1}$} \\
\emph{w/o BNNeck} & \RED{40.3$_{\pm0.8}$} & \RED{20.4$_{\pm0.3}$} & \RED{43.0$_{\pm0.7}$} & \RED{17.3$_{\pm0.1}$} & \RED{25.0$_{\pm1.2}$} & \RED{7.0$_{\pm0.3}$} & \RED{25.2$_{\pm1.7}$} & \RED{7.9$_{\pm0.2}$} \\
    		\bottomrule
			\end{tabular}
		}
	\end{center}
\vspace{-3ex}
\end{table*}

\subsection{OpenAnimals}
In this section, we describe the design principles and implementation details of \textbf{OpenAnimals}, a flexible and extensible platform for animal re-identification.
As discussed above, OpenAnimals is developed based on two core principles:

\begin{enumerate}[label=(\arabic*)]
    \item \emph{Compatibility with Person Re-Identification}:
    In recent years, person Re-ID has attracted significant attention in the computer vision community, leading to a rich set of advanced methodologies.
    Despite the differences between person and animal re-identification (as analyzed earlier), both tasks share fundamental similarities in objectives and problem formulation.
    Therefore, it is natural and important to leverage advances from person Re-ID when recognizing individual animals within a species.

    \item \emph{Support for Multiple Species}:
    A key distinction of animal Re-ID is the need to handle diverse species, each with characteristic habitats, appearance cues, and common poses.
    To date, more than 20 benchmarks covering different species have been published for animal re-identification~\cite{vcermak2024wildlifedatasets}.
    We aim for OpenAnimals to support Re-ID across these species within a unified framework.
\end{enumerate}

To meet these requirements, we conducted a comprehensive literature review and built OpenAnimals by leveraging recent advances from FastReID\footnote{\url{https://github.com/JDAI-CV/fast-reid}}~\cite{he2023fastreid} and WildLifeDatasets\footnote{\url{https://github.com/WildlifeDatasets/wildlife-datasets}}~\cite{vcermak2024wildlifedatasets}.
%
%
First, OpenAnimals inherits the core components from FastReID to ensure compatibility with person Re-ID, with essential modifications tailored to animal re-identification.
Second, OpenAnimals supports multiple species by incorporating the dataset organization and preprocessing strategies from WildLifeDatasets.
We acknowledge that the development of OpenAnimals has been greatly facilitated by FastReID and WildLifeDatasets, and we appreciate their contributions.

We envision OpenAnimals as a practical tool to accelerate research in animal Re-ID, and plan to integrate more animal-oriented designs into the platform.
Fig.~\ref{fig:openanimals_modules} illustrates the main modules of OpenAnimals, which follow the design style of widely used PyTorch-based toolkits~\cite{he2023fastreid,fan2023opengait} to ensure usability and extensibility.

\begin{table*}[!tbp]
\setlength\tabcolsep{8pt} 
	\caption{
	Revisiting core designs in AGW~\cite{ye2021deep} for animals.
    The \RED{red} (\GREEN{green}) mean results are \RED{lower} (\GREEN{higher}) than the references.
    \emph{R1} for \emph{Rank-1 Accuracy}, \emph{mAP} for \emph{mean Average Precision}.
	}
	\label{tab:revisit_AGW}
	\begin{center}
		\resizebox{0.95\linewidth}{!}{%
			\begin{tabular}{>{\centering\arraybackslash}p{5cm}|cc|cc|cc|cc}
    		\toprule
    		\multirow{2}{*}{\tabincell{c}{Method (\emph{Domain Specific})}}
            & \multicolumn{2}{c|}{\tabincell{c}{HyenaID}}
            & \multicolumn{2}{c|}{\tabincell{c}{LeopardID}}
            & \multicolumn{2}{c|}{\tabincell{c}{SeaTurtleID}}
            & \multicolumn{2}{c}{\tabincell{c}{WhaleSharkID}} \\
    		& R1 & mAP & R1 & mAP & R1 & mAP & R1 & mAP \\
    		\midrule
AGW~\cite{ye2021deep} & 56.4$_{\pm0.4}$ & 33.0$_{\pm0.5}$ & 54.2$_{\pm0.2}$ & 28.8$_{\pm0.2}$ & 85.4$_{\pm1.7}$ & 45.6$_{\pm0.6}$ & 52.3$_{\pm1.1}$ & 20.8$_{\pm0.3}$ \\
\emph{w/o Non-local Attention} & \GREEN{57.9$_{\pm2.2}$} & \GREEN{34.2$_{\pm1.2}$} & \GREEN{54.5$_{\pm2.0}$} & \RED{28.3$_{\pm0.7}$} & \RED{83.3$_{\pm0.5}$} & \RED{44.5$_{\pm0.4}$} & \GREEN{52.8$_{\pm0.4}$} & \RED{20.7$_{\pm0.3}$} \\
\emph{w/o Generalized-mean Pool} & \RED{55.3$_{\pm0.6}$} & \GREEN{33.2$_{\pm0.4}$} & \GREEN{55.5$_{\pm0.5}$} & \RED{28.4$_{\pm0.6}$} & \RED{82.4$_{\pm1.8}$} & \RED{42.9$_{\pm1.0}$} & \RED{50.8$_{\pm0.7}$} & \RED{20.3$_{\pm0.4}$} \\
\emph{w/o Weighted Triplet Loss} & \RED{55.9$_{\pm0.6}$} & \GREEN{33.4$_{\pm0.9}$} & \GREEN{55.1$_{\pm0.5}$} & \RED{27.2$_{\pm0.4}$} & \RED{84.8$_{\pm1.0}$} & \RED{44.7$_{\pm0.7}$} & \RED{51.9$_{\pm0.6}$} & \GREEN{21.4$_{\pm0.3}$} \\
    		\midrule
    		\multirow{2}{*}{\tabincell{c}{Method (\emph{Cross Domain})}}
            & \multicolumn{2}{c|}{\tabincell{c}{LeopardID\\$\rightarrow$HyenaID}}
            & \multicolumn{2}{c|}{\tabincell{c}{HyenaID\\$\rightarrow$LeopardID}}
            & \multicolumn{2}{c|}{\tabincell{c}{WhaleSharkID\\$\rightarrow$SeaTurtleID}} & \multicolumn{2}{c}{\tabincell{c}{SeaTurtleID\\$\rightarrow$WhaleSharkID}} \\
    		& R1 & mAP & R1 & mAP & R1 & mAP & R1 & mAP \\
            \midrule
AGW~\cite{ye2021deep} & 44.5$_{\pm1.6}$ & 22.5$_{\pm0.5}$ & 44.5$_{\pm1.5}$ & 18.1$_{\pm0.7}$ & 50.7$_{\pm0.8}$ & 12.6$_{\pm0.2}$ & 31.9$_{\pm0.9}$ & 9.4$_{\pm0.2}$ \\
\emph{w/o Non-local Attention} & \GREEN{45.2$_{\pm1.7}$} & \GREEN{22.9$_{\pm0.3}$} & \GREEN{46.4$_{\pm1.5}$} & \GREEN{19.2$_{\pm0.3}$} & \RED{49.0$_{\pm1.3}$} & \RED{12.1$_{\pm0.2}$} & \GREEN{33.2$_{\pm0.8}$} & \GREEN{9.7$_{\pm0.2}$} \\
\emph{w/o Generalized-mean Pool} & \GREEN{45.3$_{\pm1.3}$} & \GREEN{22.8$_{\pm0.1}$} & \GREEN{44.9$_{\pm0.5}$} & \GREEN{18.9$_{\pm0.3}$} & \RED{46.6$_{\pm1.5}$} & \RED{11.9$_{\pm0.1}$} & \RED{30.6$_{\pm1.0}$} & \RED{9.3$_{\pm0.7}$} \\
\emph{w/o Weighted Triplet Loss} & \GREEN{44.7$_{\pm1.5}$} & \GREEN{22.7$_{\pm0.3}$} & \GREEN{46.0$_{\pm0.7}$} & \GREEN{18.9$_{\pm0.5}$} & \GREEN{52.5$_{\pm1.3}$} & \GREEN{12.9$_{\pm0.4}$} & \GREEN{34.4$_{\pm1.8}$} & \GREEN{9.9$_{\pm0.6}$} \\
    		\bottomrule
			\end{tabular}
		}
	\end{center}
\vspace{-3ex}
\end{table*}
\begin{table*}[!tbp]
\setlength\tabcolsep{8pt} 
	\caption{
	Revisiting core designs in SBS~\cite{he2023fastreid} for animals.
    The \RED{red} (\GREEN{green}) mean results are \RED{lower} (\GREEN{higher}) than the references.
    \emph{R1} for \emph{Rank-1 Accuracy}, \emph{mAP} for \emph{mean Average Precision}.
	}
	\label{tab:revisit_SBS}
	\begin{center}
		\resizebox{0.95\linewidth}{!}{%
			\begin{tabular}{>{\centering\arraybackslash}p{5cm}|cc|cc|cc|cc}
    		\toprule
    		\multirow{2}{*}{\tabincell{c}{Method (\emph{Domain Specific})}}
            & \multicolumn{2}{c|}{\tabincell{c}{HyenaID}}
            & \multicolumn{2}{c|}{\tabincell{c}{LeopardID}}
            & \multicolumn{2}{c|}{\tabincell{c}{SeaTurtleID}}
            & \multicolumn{2}{c}{\tabincell{c}{WhaleSharkID}} \\
    		& R1 & mAP & R1 & mAP & R1 & mAP & R1 & mAP \\
    		\midrule
SBS~\cite{he2023fastreid} & 54.2$_{\pm1.1}$ & 29.9$_{\pm0.5}$ & 51.8$_{\pm0.5}$ & 26.7$_{\pm0.4}$ & 83.0$_{\pm0.5}$ & 44.2$_{\pm0.4}$ & 46.4$_{\pm0.2}$ & 18.7$_{\pm0.3}$ \\
\emph{w/o Freeze Training} & \GREEN{55.8$_{\pm2.1}$} & \GREEN{30.6$_{\pm0.5}$} & \GREEN{53.6$_{\pm2.2}$} & \GREEN{27.2$_{\pm1.1}$} & \RED{81.3$_{\pm0.4}$} & \RED{43.8$_{\pm0.4}$} & 46.4$_{\pm1.1}$ & \GREEN{19.2$_{\pm0.3}$} \\
\emph{w/o AutoAug} & \RED{53.2$_{\pm1.6}$} & \GREEN{30.1$_{\pm0.2}$} & \GREEN{54.2$_{\pm1.3}$} & \GREEN{27.8$_{\pm0.4}$} & \GREEN{84.0$_{\pm0.9}$} & \GREEN{44.4$_{\pm0.4}$} & \RED{46.0$_{\pm1.3}$} & 18.7$_{\pm0.3}$ \\
\emph{w/o Cosine Annealing} & 54.2$_{\pm1.1}$ & 29.9$_{\pm0.5}$ & \GREEN{52.2$_{\pm0.8}$} & \RED{25.1$_{\pm0.3}$} & \RED{80.8$_{\pm1.7}$} & \RED{39.9$_{\pm1.3}$} & \RED{44.4$_{\pm1.8}$} & \RED{17.1$_{\pm0.2}$} \\
\emph{w/o Soft Margin Triplet Loss} & 54.2$_{\pm0.4}$ & \RED{29.2$_{\pm0.1}$} & \GREEN{52.9$_{\pm0.6}$} & \RED{26.5$_{\pm0.2}$} & \RED{82.7$_{\pm1.8}$} & \GREEN{44.3$_{\pm0.4}$} & \RED{46.1$_{\pm2.6}$} & \RED{18.6$_{\pm0.4}$} \\
    		\midrule
    		\multirow{2}{*}{\tabincell{c}{Method (\emph{Cross Domain})}}
            & \multicolumn{2}{c|}{\tabincell{c}{LeopardID\\$\rightarrow$HyenaID}}
            & \multicolumn{2}{c|}{\tabincell{c}{HyenaID\\$\rightarrow$LeopardID}}
            & \multicolumn{2}{c|}{\tabincell{c}{WhaleSharkID\\$\rightarrow$SeaTurtleID}} & \multicolumn{2}{c}{\tabincell{c}{SeaTurtleID\\$\rightarrow$WhaleSharkID}} \\
    		& R1 & mAP & R1 & mAP & R1 & mAP & R1 & mAP \\
            \midrule
SBS~\cite{he2023fastreid} & 45.2$_{\pm0.2}$ & 23.1$_{\pm0.4}$ & 43.2$_{\pm0.4}$ & 18.0$_{\pm0.3}$ & 47.2$_{\pm0.8}$ & 11.0$_{\pm0.2}$ & 27.5$_{\pm0.3}$ & 7.9$_{\pm0.3}$ \\
\emph{w/o Freeze Training} & \RED{44.8$_{\pm0.9}$} & \RED{22.6$_{\pm0.6}$} & \RED{42.2$_{\pm0.6}$} & \RED{17.2$_{\pm1.2}$} & \RED{46.9$_{\pm1.1}$} & \GREEN{11.2$_{\pm0.1}$} & \GREEN{28.8$_{\pm0.6}$} & \GREEN{8.0$_{\pm0.4}$} \\
\emph{w/o AutoAug} & \GREEN{46.2$_{\pm1.4}$} & \GREEN{23.6$_{\pm0.3}$} & \GREEN{45.1$_{\pm1.5}$} & \GREEN{18.4$_{\pm0.5}$} & \RED{45.4$_{\pm1.0}$} & 11.0$_{\pm0.2}$ & \GREEN{29.4$_{\pm1.1}$} & \GREEN{8.6$_{\pm0.2}$} \\
\emph{w/o Cosine Annealing} & \RED{43.9$_{\pm1.9}$} & \RED{22.1$_{\pm0.3}$} & 43.2$_{\pm0.4}$ & 18.0$_{\pm0.3}$ & \RED{47.0$_{\pm0.4}$} & \GREEN{11.2$_{\pm0.1}$} & \GREEN{28.5$_{\pm1.1}$} & \GREEN{8.3$_{\pm0.1}$} \\
\emph{w/o Soft Margin Triplet Loss} & \GREEN{46.4$_{\pm1.9}$} & \RED{23.0$_{\pm0.1}$} & \GREEN{43.4$_{\pm0.9}$} & 18.0$_{\pm0.4}$ & \GREEN{47.7$_{\pm1.0}$} & \RED{10.7$_{\pm0.0}$} & \GREEN{28.7$_{\pm1.3}$} & \GREEN{8.2$_{\pm0.2}$} \\
    		\bottomrule
			\end{tabular}
		}
	\end{center}
\vspace{-3ex}
\end{table*}

\subsection{Revisiting Person Re-ID for Animals}
\label{sec:revisiting}
The development of OpenAnimals is a crucial prerequisite for conducting revisiting analyses of person Re-ID methods in the context of animal Re-ID.
In this section, we leverage OpenAnimals to reassess the applicability of person Re-ID techniques to animal re-identification, using representative methods such as BoT~\cite{luo2019strong}, AGW~\cite{ye2021deep}, SBS~\cite{he2023fastreid}, and MGN~\cite{wang2018learning}.
For this evaluation, we select HyenaID~\cite{HyenaID}, LeopardID~\cite{LeopardID}, SeaTurtleID~\cite{SeaTurtuleID}, and WhaleSharkID~\cite{WhaleSharkID} as benchmarks based on the following considerations:
\begin{enumerate}[label=(\arabic*)]
\item \textbf{\emph{Living Environments}}: the first two species are terrestrial, while the latter two are aquatic, enabling us to examine performance across different habitats.
\item \textbf{\emph{Collection Conditions}}: these benchmarks are collected in the wild, introducing challenging covariates such as varying illumination, occlusions, and background clutter.
\item \textbf{\emph{Dataset Statistics}}: each benchmark contains a relatively large number of samples per identity on average (\ie, $>10$), providing a robust basis for evaluation.
\end{enumerate}
\emph{Notably, OpenAnimals is designed to support multiple species, making it convenient to extend to new datasets.}

Unless otherwise specified, we adopt the following experimental settings:
\begin{enumerate}[label=(\alph*)]
\item Along with domain-specific evaluation, we also include cross-domain evaluation (\eg, LeopardID$\rightarrow$HyenaID) for more comprehensive revisiting.
\item We perform each revisiting experiment with three random seeds and report the mean results as well as the standard deviations for statistically reliable revisiting.
\item We use a \emph{disjoint-set} partition, meaning that the identities in the training and test sets do not overlap.
\item For evaluation, we select two samples from each identity as the query set and treat the remaining samples as the gallery. Evaluation metrics include rank-1 accuracy (R1) and mean Average Precision (mAP).
\item ResNet50 is used as the default backbone for all models. In addition, we follow the configuration settings for each method as implemented in FastReID, and use the reproduced performance as a reference.
\item In the revisiting experiments, mean results that fall below the reference performance are highlighted in \RED{red}, while those that exceed the reference are highlighted in \GREEN{green}.
\end{enumerate}

\subsubsection{Revisiting BoT~\cite{luo2019strong}}
BoT~\cite{luo2019strong} is well-regarded for combining several effective training and architectural strategies for person Re-ID.
Despite its simplicity, the ``tricks'' introduced in BoT have been widely adopted in subsequent research.
Specifically, the key strategies investigated in BoT include:
\begin{enumerate}[label=(\arabic*)]
    \item \emph{Random Erasing}:
    A data augmentation technique that randomly removes a rectangular region in the input image, aiming to mitigate occlusion and improve generalization.
    \item \emph{Label Smoothing}:
    This technique replaces one-hot labels with softened targets, reducing over-confidence and alleviating overfitting.
    \item \emph{Last Stride}:
    Modifying the last stride of the backbone from $2$ to $1$ increases the spatial resolution of feature maps, enabling finer-grained feature extraction.
    \item \emph{BNNeck}:
    A Batch Normalization (BN) layer is used to decouple the features optimized by triplet loss and cross-entropy loss.
    %
\end{enumerate}

In Table~\ref{tab:revisit_BoT}, we revisit these tricks on four animal Re-ID benchmarks and draw the following conclusions:
\begin{enumerate}[label=(\alph*)]
\item Somewhat surprisingly, \emph{Random Erasing} yields negative effects on HyenaID, SeaTurtleID, and WhaleSharkID$\rightarrow$SeaTurtleID.
A plausible explanation is that random erasing may remove critical fine-grained identity cues, since the inter-individual differences in animals are often more subtle as illustrated in  Fig.~\ref{fig:species}.

\item \emph{Label Smoothing}, \emph{Last Stride}, and \emph{BNNeck} are beneficial on at least three benchmarks under both domain-specific and cross-domain evaluations, which is broadly consistent with findings in person Re-ID.
\end{enumerate}

\begin{table*}[!tbp]
\setlength\tabcolsep{8pt} 
	\caption{
	Revisiting core designs in MGN~\cite{wang2018learning} for animals.
    The \RED{red} (\GREEN{green}) mean results are \RED{lower} (\GREEN{higher}) than the references.
    \emph{R1} for \emph{Rank-1 Accuracy}, \emph{mAP} for \emph{mean Average Precision}.
	}
	\label{tab:revisit_MGN}
	\begin{center}
		\resizebox{0.95\linewidth}{!}{%
			\begin{tabular}{>{\centering\arraybackslash}p{5cm}|cc|cc|cc|cc}
    		\toprule
    		\multirow{2}{*}{\tabincell{c}{Method (\emph{Domain Specific})}}
            & \multicolumn{2}{c|}{\tabincell{c}{HyenaID}}
            & \multicolumn{2}{c|}{\tabincell{c}{LeopardID}}
            & \multicolumn{2}{c|}{\tabincell{c}{SeaTurtleID}}
            & \multicolumn{2}{c}{\tabincell{c}{WhaleSharkID}} \\
    		& R1 & mAP & R1 & mAP & R1 & mAP & R1 & mAP \\
    		\midrule
MGN~\cite{wang2018learning} & 56.4$_{\pm1.5}$ & 31.5$_{\pm0.4}$ & 53.0$_{\pm1.0}$ & 27.6$_{\pm0.1}$ & 86.3$_{\pm0.2}$ & 47.2$_{\pm0.7}$ & 50.8$_{\pm0.4}$ & 21.0$_{\pm0.2}$ \\
\emph{w/o 3Parts Branch} & \RED{55.2$_{\pm0.6}$} & \RED{30.1$_{\pm0.3}$} & \GREEN{53.3$_{\pm0.3}$} & \RED{27.5$_{\pm0.5}$} & \RED{85.7$_{\pm1.1}$} & \RED{45.4$_{\pm0.3}$} & \RED{49.6$_{\pm0.9}$} & \RED{20.0$_{\pm0.4}$} \\
\emph{w/o 2Parts Branch} & \RED{54.7$_{\pm0.2}$} & \RED{30.0$_{\pm0.7}$} & \GREEN{54.0$_{\pm0.2}$} & \GREEN{27.8$_{\pm0.5}$} & \RED{83.9$_{\pm0.5}$} & \RED{44.9$_{\pm0.4}$} & \RED{50.2$_{\pm0.7}$} & \RED{20.3$_{\pm0.3}$} \\
\emph{w/o 3Parts/2Parts Branch} & \RED{49.7$_{\pm2.7}$} & \RED{27.5$_{\pm1.1}$} & \RED{49.9$_{\pm1.7}$} & \RED{24.4$_{\pm0.6}$} & \RED{80.2$_{\pm1.0}$} & \RED{41.2$_{\pm0.6}$} & \RED{43.7$_{\pm0.6}$} & \RED{17.2$_{\pm0.7}$} \\
    		\midrule
    		\multirow{2}{*}{\tabincell{c}{Method (\emph{Cross Domain})}} & \multicolumn{2}{c|}{\tabincell{c}{LeopardID\\$\rightarrow$HyenaID}} & \multicolumn{2}{c|}{\tabincell{c}{HyenaID\\$\rightarrow$LeopardID}} & \multicolumn{2}{c|}{\tabincell{c}{WhaleSharkID\\$\rightarrow$SeaTurtleID}} & \multicolumn{2}{c}{\tabincell{c}{SeaTurtleID\\$\rightarrow$WhaleSharkID}} \\
    		& R1 & mAP & R1 & mAP & R1 & mAP & R1 & mAP \\
            \midrule
MGN~\cite{wang2018learning} & 46.8$_{\pm1.3}$ & 24.5$_{\pm0.3}$ & 46.4$_{\pm0.7}$ & 19.0$_{\pm0.1}$ & 51.8$_{\pm1.5}$ & 12.7$_{\pm0.4}$ & 32.6$_{\pm1.6}$ & 9.1$_{\pm0.3}$ \\
\emph{w/o 3Parts Branch} & \RED{45.3$_{\pm0.9}$} & \RED{23.5$_{\pm0.3}$} & \RED{45.4$_{\pm1.4}$} & \RED{18.7$_{\pm0.3}$} & \RED{47.7$_{\pm1.3}$} & \RED{11.6$_{\pm0.3}$} & \RED{30.5$_{\pm0.6}$} & \RED{8.7$_{\pm0.1}$} \\
\emph{w/o 2Parts Branch} & \RED{44.8$_{\pm0.4}$} & \RED{24.0$_{\pm0.1}$} & \GREEN{47.0$_{\pm2.0}$} & \RED{18.6$_{\pm0.4}$} & \RED{51.4$_{\pm0.6}$} & \RED{12.3$_{\pm0.2}$} & \RED{31.0$_{\pm1.2}$} & \RED{8.6$_{\pm0.2}$} \\
\emph{w/o 3Parts/2Parts Branch} & \RED{40.6$_{\pm1.1}$} & \RED{21.0$_{\pm0.6}$} & \RED{40.8$_{\pm0.8}$} & \RED{16.2$_{\pm0.3}$} & \RED{40.0$_{\pm1.8}$} & \RED{9.5$_{\pm0.2}$} & \RED{27.1$_{\pm1.7}$} & \RED{7.6$_{\pm0.4}$} \\
    		\bottomrule
			\end{tabular}
		}
	\end{center}
\vspace{-3ex}
\end{table*}

\subsubsection{Revisiting AGW~\cite{ye2021deep}}
AGW~\cite{ye2021deep} is another strong baseline for person Re-ID, building upon the foundations established by BoT~\cite{luo2019strong}.
AGW introduces three major improvements:
\begin{enumerate}[label=(\arabic*)]
    \item \emph{Non-local Attention}:
    This block enhances the backbone by computing a weighted aggregation of features over all spatial positions via self-attention, enabling long-range dependency modeling.
    \item \emph{Generalized-mean Pool}:
    A learnable pooling operator that generalizes max and average pooling by introducing a parameter optimized during back-propagation, allowing more flexible feature aggregation.
    \item \emph{Weighted Triplet Loss}:
    A variant of triplet loss~\cite{hermans2017defense} that assigns weights to triplets during optimization, retaining the advantage of relative distance learning without requiring an explicit margin.
\end{enumerate}

In Table~\ref{tab:revisit_AGW}, we evaluate these components on animal Re-ID benchmarks.
Our experiments show that these components do not generalize consistently across species: none of them is effective on at least three benchmarks under both domain-specific and cross-domain evaluations.
This inconsistency further highlights the gap between person and animal Re-ID and motivates tailored designs for animal re-identification.

\subsubsection{Revisiting SBS~\cite{he2023fastreid}}
SBS~\cite{he2023fastreid} is an unpublished method provided in the FastReID repository.
It introduces the following key designs on top of BoT~\cite{luo2019strong}:
\begin{enumerate}[label=(\arabic*)]
    \item \emph{Freeze Training}:
    This technique freezes backbone parameters for a few iterations at the beginning of training, aiming to stabilize early optimization.
    \item \emph{AutoAug}:
    A data augmentation strategy that automatically searches for effective augmentation policies within a predefined search space to improve generalization.
    \item \emph{Cosine Annealing}:
    This learning rate schedule adjusts the learning rate for each parameter group using a cosine annealing strategy, which gradually reduces the learning rate over time.
    \item \emph{Soft Margin Triplet Loss}:
    A triplet-loss variant that replaces the fixed margin with a soft margin, potentially allowing more flexible optimization.
\end{enumerate}

We revisit these designs using a similar experimental setup, and summarize the results in Table~\ref{tab:revisit_SBS}.
From these experiments, we draw the following conclusions:
\begin{enumerate}[label=(\alph*)]
    \item In contrast to person Re-ID, removing \emph{Freeze Training}, \emph{AutoAug}, or \emph{Soft Margin Triplet Loss} leads to performance improvements on most animal Re-ID benchmarks.
    \item \emph{Cosine Annealing} consistently benefits most experiments under both domain-specific and cross-domain evaluations, suggesting its general utility for animal Re-ID.
\end{enumerate}

\subsubsection{Revisiting MGN~\cite{wang2018learning}}
MGN~\cite{wang2018learning} is a representative method that combines global and part-based features by horizontally splitting the backbone feature maps.
Its core idea is a multi-branch architecture that enables simultaneous extraction of coarse-grained and fine-grained representations.
In addition to a global branch, MGN includes two part branches: the \emph{2Parts Branch} (2-part features) and the \emph{3Parts Branch} (3-part features).

In Table~\ref{tab:revisit_MGN}, we extend this design to animal Re-ID by revisiting the effectiveness of the multi-branch architecture.
Interestingly, multi-granularity feature extraction remains beneficial for animals, improving performance on at least three benchmarks under both domain-specific and cross-domain evaluations.

\begin{figure*}[t]
	\centering
	\includegraphics[width=0.95\linewidth]{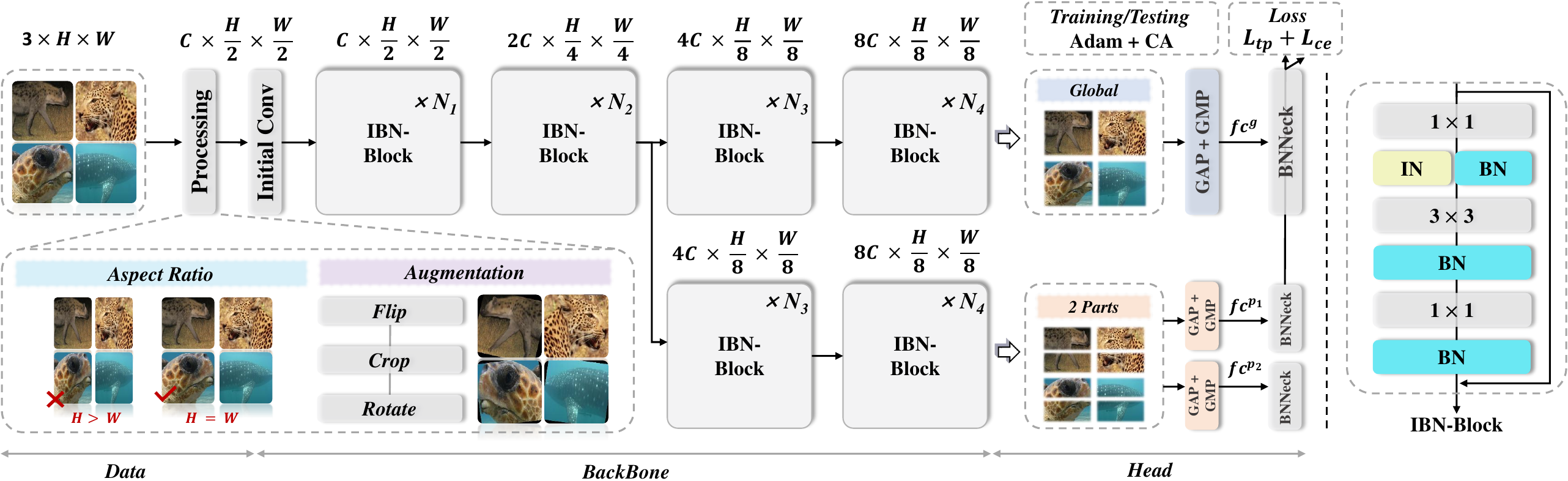}
\caption{
Illustration of ARBase++.
\emph{IBN}, \emph{IN}, and \emph{BN} denote \emph{Instance--Batch}, \emph{Instance}, and \emph{Batch Normalization}, respectively.
$[N_{1}, N_{2}, N_{3}, N_{4}]$ denotes the number of blocks in each stage (\eg, $[3, 4, 6, 3]$ for ResNet-50).
\emph{GAP} and \emph{GMP} denote \emph{Global Average Pooling} and \emph{Global Max Pooling}, respectively.
\emph{CA} denotes \emph{Cosine Annealing}.
$L_{tp}$ and $L_{ce}$ denote \emph{Triplet Loss} and \emph{Cross-Entropy Loss}, respectively.
}
	\label{fig:ARBase++}
\vspace{-3ex}
\end{figure*}

\subsubsection{Summary}
Through extensive revisiting experiments, we find that many techniques developed for person Re-ID exhibit limited generalization when directly applied to animal Re-ID.
This discrepancy is largely attributable to the substantial differences between the two tasks, as discussed earlier.
Meanwhile, we also identify several useful techniques that generalize well across species and evaluation settings.
The remaining challenge is to effectively consolidate these insights into a reliable animal Re-ID baseline.

\subsection{ARBase++: A Strong Baseline for Animal Re-ID}
In this section, we establish a strong baseline, termed ARBase++, for animal re-identification.
ARBase++ is intentionally designed as a baseline rather than a highly specialized architecture.
Its value lies in consolidating empirically reliable components under a unified protocol, rather than introducing an isolated new module.
To facilitate modular design and ensure flexibility, we divide the pipeline into five modules.
Our primary goal is to avoid overly complex designs, thereby promoting robust generalization across diverse species.
%

\subsubsection{Data}
The \emph{Data} module is responsible for dataset sampling and data augmentation.
Here, we highlight key differences from person Re-ID:

\begin{enumerate}[label=(\arabic*)]
    \item \textbf{Input aspect ratio.}
    An often overlooked but critical factor is the choice of input aspect ratio.
    Since most human subjects are captured in an upright pose, almost all person Re-ID methods use input resolutions where \emph{the width is smaller than the height} (\eg, $[256, 128]$ for BoT~\cite{luo2019strong} and $[384, 128]$ for MGN~\cite{wang2018learning}).
    However, this prior does not hold for animals, whose common poses and viewpoints are species-dependent (Fig.~\ref{fig:species}).
    Therefore, we recommend using resolutions where \emph{the width is equal to or greater than the height} (\eg, $[384, 384]$ in our experiments).
    This simple change yields a significant performance gain across multiple species.

    \item \textbf{Augmentation policy.}
    Based on our revisiting experiments on BoT~\cite{luo2019strong} and SBS~\cite{he2023fastreid}, we omit \emph{Random Erasing} and \emph{AutoAug} in ARBase++.
    Instead, we adopt a simple combination of:
    (a) \emph{Flip}: random horizontal flip;
    (b) \emph{Crop}: random crop before resizing to $[384, 384]$;
    (c) \emph{Rotate}: random rotation with a maximum degree of $20^\circ$.
    The probability of each augmentation is uniformly set to $0.5$.
\end{enumerate}

\subsubsection{Backbone}
The \emph{Backbone} module extracts identity-related features from input images.
Considering the balance between effectiveness and efficiency, we use ResNet-50 pretrained on ImageNet as the backbone, with the following enhancements:

\begin{enumerate}[label=(\arabic*)]
    \item We modify the last stride to $1$, following BoT~\cite{luo2019strong} (Table~\ref{tab:revisit_BoT}), to obtain higher-resolution feature maps that better preserve fine-grained identity cues.
    \item We replace Batch Normalization (BN) with Instance-Batch Normalization (IBN)~\cite{pan2018two}, which combines Instance Normalization (IN) and Batch Normalization (BN).
    The rationale is that IN helps learn representations that are less sensitive to appearance changes (\eg, environment- or illumination-induced shifts), while BN is important for preserving content-related information.
    \item Motivated by our observations from revisiting MGN~\cite{wang2018learning}, we introduce a two-branch architecture to learn \emph{global} and \emph{fine-grained} features simultaneously.
        The two branches share weights in the first two stages, while using independent weights in the last two stages of the backbone.
        Compared to our previous ARBase~\cite{hou2025openanimals}, we remove the \emph{3Parts} branch in ARBase++ for improved computational efficiency.
\end{enumerate}

\subsubsection{Head}
The \emph{Head} module processes features extracted by the \emph{Backbone} and prepares them for loss computation.
To maintain simplicity and generalization, we adopt a lightweight head: we aggregate spatial features via \emph{Global Pooling}, and then apply a \emph{Linear} layer to obtain compact embeddings.
In particular,
\begin{enumerate}[label=(\arabic*)]
\item \textbf{Global pooling with complementary statistics.}
We combine \emph{Global Average Pooling (GAP)} and \emph{Global Max Pooling (GMP)} for spatial aggregation.
GAP captures holistic appearance cues, whereas GMP emphasizes the most discriminative local responses; their combination yields more stable representations under occlusion and background clutter.

\item \textbf{Multi-part features via horizontal bins.}
To capture fine-grained identity cues, we adopt a simple part-based representation by horizontally splitting the feature map into $B$ bins (\eg, $B{=}1$ for the \emph{global} branch, and $B{=}2$ for the \emph{fine-grained} branch).
Each bin is pooled independently to obtain part-level embeddings.
Here, $B{=}1$ corresponds to a global feature and $B{=}2$ provides two coarse yet complementary parts.
This strategy avoids explicit keypoint/part detection, and thus remains applicable across diverse species and pose patterns.
\end{enumerate}

Additionally, we employ BNNeck~\cite{luo2019strong} to decouple the feature spaces for metric learning and classification.
Specifically, we use the pre-BN embeddings to compute the triplet loss (preserving metric structure) and the post-BN embeddings to compute the cross-entropy loss (stabilizing classification with normalized features).
At inference time, we use features before BN for retrieval unless otherwise stated.

\subsubsection{Loss}
The \emph{Loss} module supervises the entire training process.
We adopt a combination of triplet loss $L_{tp}$ and cross-entropy loss $L_{ce}$, both of which are widely used in person re-identification.

Specifically, the features before BNNeck are used to compute $L_{tp}$, while those after BNNeck are used to compute class scores for $L_{ce}$:
\begin{equation}
\label{eq_triplet_ce}
\begin{aligned}
\small
L_{{tp}} =&  \frac{1}{ N_{b} } \sum_{i=1}^{N_{b}} \mathrm{max}(0, m + d_{pos}^{i} - d_{neg}^{i}) \\
L_{{ce}} =&  - \frac{1}{ N_{b} } \sum_{i=1}^{N_{b}} \sum_{c=1}^{N_{c}} q_{c}^{i} \log p_{c}^{i} \\
\end{aligned}
\end{equation}
where $N_{b}$ is the number of training samples in a batch and $N_{c}$ is the number of identities in the training set, with each identity regarded as a class.

For triplet loss, $m$ is a margin hyper-parameter, and $d_{pos}^{i}$ and $d_{neg}^{i}$ represent the largest positive pair distance and the smallest negative pair distance for a sample~\cite{hermans2017defense} (\ie, hard example mining within the triplets).
For cross-entropy loss, $p_{c}^{i}$ denotes the predicted probabilities for the training identities, and $q_{c}^{i}$ is the soft version of one-hot identity labels generated by label smoothing~\cite{luo2019strong}:
\begin{equation}
\label{eq_label_smooth}
\small
	q_{c}^{i} =\left\{
	\begin{aligned}
		& 1 - \epsilon~~~~~~~~~~\mathrm{if}~c=y\\
		& \frac{\epsilon}{N_{c}-1}~~~~~~\mathrm{otherwise}
	\end{aligned}
	\right.
\end{equation}
where $y$ is the index of the ground-truth class, and $\epsilon$ is a small constant that encourages the model to be less confident during training.

\subsubsection{Training/Testing}
\emph{Training/Testing} encompasses the optimization strategies used during training and the procedures for making predictions on unseen samples.

For \emph{Training}, we use the popular Adam optimizer and adopt a cosine annealing strategy to adjust the learning rate~\cite{luo2019strong, he2023fastreid}.
Furthermore, the learning rate is fixed for the initial training epochs and then decayed following a cosine annealing schedule.
For \emph{Testing}, we stack the global and part-level features before BNNeck as embeddings for each sample to match the probe and gallery sets.
The Euclidean distance is first computed across different parts and each probe sample is assigned the identity label of the gallery sample with the smallest averaged distance.
As in the revisiting experiments, rank-1 accuracy (R1) and mean Average Precision (mAP) are used as evaluation metrics.

\subsubsection{Summary}
ARBase++ provides a practical reference for animal Re-ID research by consolidating empirically reliable components into a simple and reproducible baseline.
Our approach is similar in spirit to MGN~\cite{wang2018learning} for person re-identification and GaitBase~\cite{fan2023opengait} for gait recognition.
Without relying on complex modifications, these methods provide competitive and reproducible reference performance and are widely adopted in practical systems due to their conceptually simple designs and strong generalization abilities.
We hope that ARBase++ will serve as a solid starting point and save valuable effort for future advancements in animal re-identification.

%% file: 4_experiments.tex
\begin{table}[!tbp]
\centering
\setlength\tabcolsep{2pt} 
	\caption{
	Dataset statistics. \emph{\#ID} and \emph{\#Img} for number of identities and images in each subset.
	}
	\label{tab:datasets}
			\begin{tabularx}{0.95\linewidth}{>{\centering\arraybackslash}X|cc|cc|cc}
		\hline
		\multirow{2}{*}{Datasets} & \multicolumn{2}{c|}{Train Set} & \multicolumn{2}{c|}{Probe Set} & \multicolumn{2}{c}{Gallery Set} \\
		& \#ID & \#Img  & \#ID & \#Img & \#ID & \#Img \\
		\midrule
		HyenaID~\cite{HyenaID} & 145 & 1535 & 110 & 220 & 111 & 1374 \\
		LeopardID~\cite{LeopardID} & 260 & 3058 & 122 & 244 & 170 & 3504 \\
		SeaTurtleID~\cite{SeaTurtuleID} & 224 & 3790 & 172 & 344 & 176 & 3448 \\
		WhaleSharkID~\cite{WhaleSharkID} & 320 & 3847 & 197 & 394 & 223 & 3452 \\
		\bottomrule
	\end{tabularx}
\vspace{-3ex}
\end{table}
\begin{table*}[!tbp]
\setlength\tabcolsep{8pt} 
\caption{
Domain-specific and cross-domain performance comparison.
Within each column, the best result is highlighted in \textbf{bold}, and the superscript reports the improvement over the best baseline, which is marked with \underline{underline}.
\emph{R1} denotes \emph{Rank-1 Accuracy}, and \emph{mAP} denotes \emph{mean Average Precision}.
}
	\label{tab:performance_comparison}
	\begin{center}
		\resizebox{0.95\linewidth}{!}{%
			\begin{tabular}{>{\centering\arraybackslash}p{4cm}|cc|cc|cc|cc}
    		\toprule
    		\multirow{2}{*}{\tabincell{c}{Method\\(\emph{Domain Specific})}} & \multicolumn{2}{c|}{HyenaID} & \multicolumn{2}{c|}{LeopardID} & \multicolumn{2}{c|}{SeaTurtleID} & \multicolumn{2}{c}{WhaleSharkID} \\
    		& R1 & mAP & R1 & mAP & R1 & mAP & R1 & mAP \\
    		\midrule
BoT~\cite{luo2019strong} & \underline{58.2}$_{\pm0.4}$ & \underline{34.4}$_{\pm0.8}$ & \underline{54.9}$_{\pm0.0}$ & 27.9$_{\pm0.2}$ & 83.5$_{\pm0.4}$ & 42.1$_{\pm0.7}$ & \underline{52.7}$_{\pm0.6}$ & 20.9$_{\pm0.0}$ \\
AGW~\cite{ye2021deep} & 56.4$_{\pm0.4}$ & 33.0$_{\pm0.5}$ & 54.2$_{\pm0.2}$ & \underline{28.8}$_{\pm0.2}$ & 85.4$_{\pm1.7}$ & 45.6$_{\pm0.6}$ & 52.3$_{\pm1.1}$ & 20.8$_{\pm0.3}$ \\
SBS~\cite{he2023fastreid} & 54.2$_{\pm1.1}$ & 29.9$_{\pm0.5}$ & 51.8$_{\pm0.5}$ & 26.7$_{\pm0.4}$ & 83.0$_{\pm0.5}$ & 44.2$_{\pm0.4}$ & 46.4$_{\pm0.2}$ & 18.7$_{\pm0.3}$ \\
MGN~\cite{wang2018learning} & 56.4$_{\pm1.5}$ & 31.5$_{\pm0.4}$ & 53.0$_{\pm1.0}$ & 27.6$_{\pm0.1}$ & \underline{86.3}$_{\pm0.2}$ & \underline{47.2}$_{\pm0.7}$ & 50.8$_{\pm0.4}$ & \underline{21.0}$_{\pm0.2}$ \\
ARBase(\bftab{Ours}) & 72.7$_{\pm0.6}$ & 44.3$_{\pm0.4}$ & 64.5$_{\pm0.2}$ & 37.1$_{\pm0.4}$ & 87.3$_{\pm0.8}$ & 55.7$_{\pm0.4}$ & 61.7$_{\pm0.9}$ & 29.4$_{\pm0.3}$ \\
ARBase++(\bftab{Ours}) & \bftab{79.4}$_{\pm0.6}^{\BLUE{\uparrow 21.2}}$ & \bftab{51.6}$_{\pm0.3}^{\BLUE{\uparrow 17.2}}$ & \bftab{64.9}$_{\pm1.7}^{\BLUE{\uparrow 10.0}}$ & \bftab{37.8}$_{\pm0.6}^{\BLUE{\uparrow 9.0}}$ & \bftab{90.3}$_{\pm0.7}^{\BLUE{\uparrow 4.0}}$ & \bftab{57.3}$_{\pm0.7}^{\BLUE{\uparrow 10.1}}$ & \bftab{66.5}$_{\pm0.5}^{\BLUE{\uparrow 13.8}}$ & \bftab{33.9}$_{\pm0.1}^{\BLUE{\uparrow 12.9}}$ \\
            \midrule
            \midrule
    		\multirow{2}{*}{\tabincell{c}{Method\\(\emph{Cross Domain})}} & \multicolumn{2}{c|}{\tabincell{c}{LeopardID\\$\rightarrow$HyenaID}} & \multicolumn{2}{c|}{\tabincell{c}{HyenaID\\$\rightarrow$LeopardID}} & \multicolumn{2}{c|}{\tabincell{c}{WhaleSharkID\\$\rightarrow$SeaTurtleID}} & \multicolumn{2}{c}{\tabincell{c}{SeaTurtleID\\$\rightarrow$WhaleSharkID}} \\
    		& R1 & mAP & R1 & mAP & R1 & mAP & R1 & mAP \\
    		\midrule
BoT~\cite{luo2019strong} & 45.3$_{\pm0.9}$ & 22.3$_{\pm0.3}$ & 44.5$_{\pm1.6}$ & 18.3$_{\pm0.4}$ & 49.5$_{\pm1.5}$ & 12.5$_{\pm0.1}$ & 31.5$_{\pm1.3}$ & 9.1$_{\pm0.6}$ \\
AGW~\cite{ye2021deep} & 44.5$_{\pm1.6}$ & 22.5$_{\pm0.5}$ & 44.5$_{\pm1.5}$ & 18.1$_{\pm0.7}$ & 50.7$_{\pm0.8}$ & 12.6$_{\pm0.2}$ & 31.9$_{\pm0.9}$ & \underline{9.4}$_{\pm0.2}$ \\
SBS~\cite{he2023fastreid} & 45.2$_{\pm0.2}$ & 23.1$_{\pm0.4}$ & 43.2$_{\pm0.4}$ & 18.0$_{\pm0.3}$ & 47.2$_{\pm0.8}$ & 11.0$_{\pm0.2}$ & 27.5$_{\pm0.3}$ & 7.9$_{\pm0.3}$ \\
MGN~\cite{wang2018learning} & \underline{46.8}$_{\pm1.3}$ & \underline{24.5}$_{\pm0.3}$ & \underline{46.4}$_{\pm0.7}$ & \underline{19.0}$_{\pm0.1}$ & \underline{51.8}$_{\pm1.5}$ & \underline{12.7}$_{\pm0.4}$ & \underline{32.6}$_{\pm1.6}$ & 9.1$_{\pm0.3}$ \\
ARBase(\bftab{Ours}) & 51.7$_{\pm0.6}$ & 27.2$_{\pm0.3}$ & 52.0$_{\pm0.6}$ & 21.1$_{\pm0.1}$ & 51.1$_{\pm0.5}$ & 13.6$_{\pm0.3}$ & 36.5$_{\pm0.6}$ & 11.2$_{\pm0.1}$ \\
ARBase++(\bftab{Ours}) & \bftab{55.6}$_{\pm0.6}^{\BLUE{\uparrow 8.8}}$ & \bftab{29.9}$_{\pm0.6}^{\BLUE{\uparrow 5.4}}$ & \bftab{52.6}$_{\pm0.5}^{\BLUE{\uparrow 6.2}}$ & \bftab{21.7}$_{\pm0.2}^{\BLUE{\uparrow 2.7}}$ & \bftab{60.9}$_{\pm1.3}^{\BLUE{\uparrow 9.1}}$ & \bftab{15.9}$_{\pm0.2}^{\BLUE{\uparrow 3.2}}$ & \bftab{38.8}$_{\pm1.8}^{\BLUE{\uparrow 6.2}}$ & \bftab{12.5}$_{\pm0.5}^{\BLUE{\uparrow 3.1}}$ \\
    		\bottomrule	
			\end{tabular}
		}
	\end{center}
\vspace{-3ex}
\end{table*}

\section{Experiments}
\label{sec:experiments}
\subsection{Setup}
\subsubsection{Datasets}
In Section~\ref{sec:revisiting}, we briefly introduced the datasets used in our experiments, namely HyenaID~\cite{HyenaID}, LeopardID~\cite{LeopardID}, SeaTurtleID~\cite{SeaTurtuleID}, and WhaleSharkID~\cite{WhaleSharkID}.
Detailed statistics are reported in Table~\ref{tab:datasets}.
Unless otherwise stated, we adopt a \emph{disjoint-set} split, \ie, the identities used for training and testing do not overlap.

\subsubsection{Implementation Details}
All models are implemented within the OpenAnimals framework.
To ensure a fair comparison, we apply \emph{a unified set of hyper-parameters} across all animal datasets, while for person Re-ID baselines we strictly follow their original configurations.
The complete implementation will be released at \url{https://github.com/hshustc/OpenAnimals}.

Following Section~\ref{sec:approach}, input images are resized to $[384,384]$ and augmented with random horizontal flip, random crop, and random rotation (maximum $20^\circ$), each with probability $0.5$.
ARBase++ is trained with a batch size of $(4, 8)$, \ie, $4$ identities and $8$ samples per identity.
For the loss functions, the margin in the triplet loss in Eq.~\eqref{eq_triplet_ce} is set to $m{=}0.3$, and the label-smoothing coefficient in Eq.~\eqref{eq_label_smooth} is set to $\epsilon{=}0.1$.

We use the Adam optimizer with an initial learning rate of $3.5 \times 10^{-4}$.
The learning rate is kept constant for the first 60 epochs and then decayed using cosine annealing over the remaining 60 epochs, with a minimum learning rate of $3.5 \times 10^{-6}$.
All models are trained for a total of 120 epochs.

\subsection{Performance Comparison}
In Table~\ref{tab:performance_comparison}, we compare ARBase++ with representative person Re-ID baselines on four animal benchmarks, including BoT~\cite{luo2019strong}, AGW~\cite{ye2021deep}, SBS~\cite{he2023fastreid}, and MGN~\cite{wang2018learning}.
From the results, we make the following observations:
\begin{enumerate}[label=(\arabic*)]
    \item Although these baselines achieve remarkable accuracy on person Re-ID, they do not generalize well to animal benchmarks, highlighting the substantial gap between the two tasks.
    \item Under domain-specific evaluation, the simple yet strong BoT baseline achieves the best rank-1 accuracy on HyenaID, LeopardID, and WhaleSharkID among the person Re-ID baselines.
    This suggests that simple and well-regularized designs can be more reliable than overly specialized tricks when the target identities and visual cues differ from humans.
    \item Under cross-domain evaluation, MGN yields the strongest baseline performance, suggesting that multi-granularity representation learning is particularly helpful for domain transfer.
    This observation indicates that local texture cues and partial visibility are important for animal Re-ID, especially when the source and target species have different poses and habitats.
    \item Across both domain-specific and cross-domain settings, ARBase++ achieves strong performance without relying on complex modifications, and outperforms the representative person Re-ID baselines by a clear margin.
    For example, compared to the best baseline results, ARBase++ improves rank-1 accuracy by 21.2\% on HyenaID, 13.8\% on WhaleSharkID, 8.8\% on LeopardID$\rightarrow$HyenaID, and 9.1\% on WhaleSharkID$\rightarrow$SeaTurtleID, demonstrating its effectiveness and robustness as a strong base model for animal Re-ID.
    \item Compared to ARBase, ARBase++ further improves performance, \eg, by 6.7\% on HyenaID, 4.8\% on WhaleSharkID, 3.9\% on LeopardID$\rightarrow$HyenaID, and 9.8\% on WhaleSharkID$\rightarrow$SeaTurtleID in terms of rank-1 accuracy.
    It is worth emphasizing that these gains are achieved while significantly reducing computational cost; detailed statistics are provided in Section~\ref{sec:complexity}.
\end{enumerate}
Overall, these comparisons show that the main value of ARBase++ is not only higher accuracy, but also a set of transferable design principles: use pose-agnostic inputs, preserve fine-grained spatial cues, avoid unstable human-oriented augmentations, and combine global and local evidence under a simple unified pipeline.

\subsection{Ablation Study}
To evaluate the effectiveness of the empirically selected choices in the five modules of ARBase++, we conduct comprehensive ablation studies for each module.
Unless otherwise stated, we follow the same experimental protocol as in Section~\ref{sec:experiments}, and vary only one factor at a time.
It is important to emphasize that \emph{our goal is to develop a robust base model that generalizes well across species and domains, rather than over-optimizing performance on a single benchmark}.

\subsubsection{Ablation Study on \emph{Data}}
Table~\ref{tab:ablation_data} summarizes the ablation results for the \emph{Data} module, where we focus on two key factors: \emph{input aspect ratio} and \emph{augmentation policy}.

\textbf{Input Aspect Ratio.}
A critical but often under-discussed difference between person Re-ID and animal Re-ID lies in the implicit pose prior encoded by the input resolution.
Person Re-ID typically adopts a tall aspect ratio (height $>$ width) to match upright human poses (\eg, [256,128] in BoT and [384,128] in MGN).
However, animals exhibit species-dependent pose patterns (quadrupedal, swimming, side views, etc.), and the identity-bearing regions may occupy different spatial layouts (Fig.~\ref{fig:species}).
Motivated by this, we adjust the input setting to a more pose-agnostic resolution by using [384,384], \eg, [256,128] $\!\rightarrow\!$ [384,384] for BoT and [384,128] $\!\rightarrow\!$ [384,384] for MGN.
As shown in the first part of Table~\ref{tab:ablation_data}, this modification consistently improves the baselines by a clear margin, indicating that a suitable resolution choice is a first-order factor for animal Re-ID.
This finding suggests that input aspect ratio should be treated as a task prior rather than a minor implementation detail.
Nevertheless, even with this adjustment, the enhanced baselines remain below ARBase++, suggesting that the performance gap cannot be closed by resizing alone and that a carefully consolidated pipeline is still necessary.

\textbf{Augmentation Policy.}
In the second part of Table~\ref{tab:ablation_data}, we validate the effectiveness of our curated augmentation policy.
Random horizontal flip is widely adopted in person Re-ID and remains natural for animal Re-ID, since camera viewpoints and shooting directions in the wild are largely unconstrained.
Therefore, we take the model equipped with random flip as the baseline setting.
On top of this, we progressively incorporate random crop and random rotation, which further improve performance across benchmarks, supporting the use of simple augmentations that do not rely on human-specific priors.
Meanwhile, more aggressive augmentations (\eg, AutoAug, Random Erasing) are excluded in ARBase++ due to their inconsistent gains in our revisiting study and their potential to corrupt subtle identity cues.
This implies that augmentation policies designed for person Re-ID may not transfer directly to animals, where individual-specific texture regions can be small and easily occluded.

\begin{table*}[!tbp]
\setlength\tabcolsep{6pt} 
\caption{
Ablation study on \emph{Data}.
Flip/Crop/Rotate denote random horizontal flip, random crop, and random rotation, respectively.
\emph{R1} denotes \emph{Rank-1 Accuracy}, and \emph{mAP} denotes \emph{mean Average Precision}.
Within each group, the best results are highlighted in \textbf{bold}, and the second-best results are marked with \underline{underline}.
}
	\label{tab:ablation_data}
	\begin{center}
		\resizebox{0.95\linewidth}{!}{%
			\begin{tabular}{>{\centering\arraybackslash}p{2.75cm}|>{\centering\arraybackslash}p{2.75cm}|cc|cc|cc|cc}
    		\toprule
    		\multirow{2}{*}{\tabincell{c}{Method}} & \multirow{2}{*}{\tabincell{c}{Input\\Resolution}} & \multicolumn{2}{c|}{HyenaID} & \multicolumn{2}{c|}{WhaleSharkID} & \multicolumn{2}{c|}{\tabincell{c}{LeopardID\\$\rightarrow$HyenaID}} & \multicolumn{2}{c}{\tabincell{c}{SeaTurtleID\\$\rightarrow$WhaleSharkID}} \\
    		& & R1 & mAP & R1 & mAP & R1 & mAP & R1 & mAP \\
            \midrule
BoT~\cite{luo2019strong} & [256, 128] & 58.2$_{\pm0.4}$ & 34.4$_{\pm0.8}$ & 52.7$_{\pm0.6}$ & 20.9$_{\pm0.0}$ & 45.3$_{\pm0.9}$ & 22.3$_{\pm0.3}$ & 31.5$_{\pm1.3}$ & 9.1$_{\pm0.6}$ \\
AGW~\cite{ye2021deep} & [256, 128] & 56.4$_{\pm0.4}$ & 33.0$_{\pm0.5}$ & 52.3$_{\pm1.1}$ & 20.8$_{\pm0.3}$ & 44.5$_{\pm1.6}$ & 22.5$_{\pm0.5}$ & 31.9$_{\pm0.9}$ & 9.4$_{\pm0.2}$ \\
SBS~\cite{he2023fastreid} & [384, 128] & 54.2$_{\pm1.1}$ & 29.9$_{\pm0.5}$ & 46.4$_{\pm0.2}$ & 18.7$_{\pm0.3}$ & 45.2$_{\pm0.2}$ & 23.1$_{\pm0.4}$ & 27.5$_{\pm0.3}$ & 7.9$_{\pm0.3}$ \\
MGN~\cite{wang2018learning} & [384, 128] & 56.4$_{\pm1.5}$ & 31.5$_{\pm0.4}$ & 50.8$_{\pm0.4}$ & 21.0$_{\pm0.2}$ & 46.8$_{\pm1.3}$ & 24.5$_{\pm0.3}$ & 32.6$_{\pm1.6}$ & 9.1$_{\pm0.3}$ \\
\midrule
BoT~\cite{luo2019strong} & [384, 384] & 60.5$_{\pm1.1}$ & 36.8$_{\pm0.4}$ & 57.4$_{\pm0.6}$ & 24.3$_{\pm0.3}$ & 46.7$_{\pm2.5}$ & 25.1$_{\pm0.6}$ & \underline{36.1}$_{\pm1.6}$ & 10.7$_{\pm0.4}$ \\
AGW~\cite{ye2021deep} & [384, 384] & \underline{62.4}$_{\pm0.4}$ & \underline{37.3}$_{\pm0.6}$ & \underline{59.1}$_{\pm1.8}$ & 25.8$_{\pm1.0}$ & 49.1$_{\pm1.0}$ & 26.3$_{\pm0.5}$ & 35.7$_{\pm0.4}$ & \underline{11.0}$_{\pm0.1}$ \\
SBS~\cite{he2023fastreid} & [384, 384] & 59.4$_{\pm1.5}$ & 33.7$_{\pm1.2}$ & 55.8$_{\pm0.7}$ & 24.5$_{\pm0.2}$ & 48.6$_{\pm1.7}$ & 25.7$_{\pm0.4}$ & 30.5$_{\pm0.5}$ & 8.4$_{\pm0.2}$ \\
MGN~\cite{wang2018learning} & [384, 384] & 59.8$_{\pm1.3}$ & 35.4$_{\pm1.0}$ & 58.7$_{\pm1.3}$ & \underline{26.0}$_{\pm0.2}$ & \underline{52.6}$_{\pm2.1}$ & \underline{27.8}$_{\pm0.3}$ & 33.3$_{\pm0.8}$ & 9.6$_{\pm0.1}$ \\
\midrule
ARBase++(\bftab{Ours}) & [384, 384] & \bftab{79.4}$_{\pm0.6}$ & \bftab{51.6}$_{\pm0.3}$ & \bftab{66.5}$_{\pm0.5}$ & \bftab{33.9}$_{\pm0.1}$ & \bftab{55.6}$_{\pm0.6}$ & \bftab{29.9}$_{\pm0.6}$ & \bftab{38.8}$_{\pm1.8}$ & \bftab{12.5}$_{\pm0.5}$ \\
            \midrule
            \midrule		
            \multirow{2}{*}{\tabincell{c}{Method}} & \multirow{2}{*}{\tabincell{c}{Data\\Augmentation}} & \multicolumn{2}{c|}{HyenaID} & \multicolumn{2}{c|}{WhaleSharkID} & \multicolumn{2}{c|}{\tabincell{c}{LeopardID\\$\rightarrow$HyenaID}} & \multicolumn{2}{c}{\tabincell{c}{SeaTurtleID\\$\rightarrow$WhaleSharkID}} \\
    		& & R1 & mAP & R1 & mAP & R1 & mAP & R1 & mAP \\
    		\midrule
\multirow{3}{*}{ARBase++(\bftab{Ours})}
& Flip & 77.1$_{\pm1.5}$ & 49.0$_{\pm0.1}$ & 62.9$_{\pm0.7}$ & 30.8$_{\pm0.3}$ & 54.1$_{\pm0.7}$ & 29.2$_{\pm0.3}$ & \bftab{40.4}$_{\pm0.7}$ & \bftab{12.7}$_{\pm0.1}$ \\
& Flip/Crop & \underline{78.3}$_{\pm2.0}$ & \underline{51.3}$_{\pm0.8}$ & \bftab{66.8}$_{\pm0.5}$ & \bftab{34.4}$_{\pm0.2}$ & \underline{55.3}$_{\pm0.8}$ & \bftab{30.1}$_{\pm0.1}$ & 38.4$_{\pm0.7}$ & 12.0$_{\pm0.3}$ \\
& Flip/Crop/Rotate & \bftab{79.4}$_{\pm0.6}$ & \bftab{51.6}$_{\pm0.3}$ & \underline{66.5}$_{\pm0.5}$ & \underline{33.9}$_{\pm0.1}$ & \bftab{55.6}$_{\pm0.6}$ & \underline{29.9}$_{\pm0.6}$ & \underline{38.8}$_{\pm1.8}$ & \underline{12.5}$_{\pm0.5}$ \\
    		\bottomrule	
			\end{tabular}
		}
	\end{center}
\vspace{-3ex}
\end{table*}

\begin{table*}[!tbp]
\setlength\tabcolsep{8pt} 
\caption{
Ablation study on \emph{Backbone}.
\emph{Last Stride} denotes setting the last stride of the backbone to $1$, and \emph{IBN} denotes Instance--Batch Normalization.
\emph{1Parts/2Parts/3Parts} denote the multi-granularity architecture for learning global, 2-part, and 3-part features, respectively.
\emph{R1} denotes \emph{Rank-1 Accuracy}, and \emph{mAP} denotes \emph{mean Average Precision}.
The best results are highlighted in \textbf{bold}, and the second-best results are marked with \underline{underline}.
}
	\label{tab:ablation_backbone}
	\begin{center}
		\resizebox{0.95\linewidth}{!}{%
			\begin{tabular}{>{\centering\arraybackslash}p{4cm}|cc|cc|cc|cc}
    		\toprule
    		\multirow{2}{*}{\tabincell{c}{Settings}} & \multicolumn{2}{c|}{HyenaID} & \multicolumn{2}{c|}{WhaleSharkID} & \multicolumn{2}{c|}{\tabincell{c}{LeopardID\\$\rightarrow$HyenaID}} & \multicolumn{2}{c}{\tabincell{c}{SeaTurtleID\\$\rightarrow$WhaleSharkID}} \\
    		& R1 & mAP & R1 & mAP & R1 & mAP & R1 & mAP \\
            \midrule
\emph{Default} & \bftab{79.4}$_{\pm0.6}$ & \bftab{51.6}$_{\pm0.3}$ & \underline{66.5}$_{\pm0.5}$ & \bftab{33.9}$_{\pm0.1}$ & \bftab{55.6}$_{\pm0.6}$ & \bftab{29.9}$_{\pm0.6}$ & 38.8$_{\pm1.8}$ & \underline{12.5}$_{\pm0.5}$ \\
\midrule
\emph{w/o Last Stride} & \underline{78.2}$_{\pm0.7}$ & \underline{50.0}$_{\pm0.2}$ & \bftab{67.0}$_{\pm1.0}$ & 33.1$_{\pm0.2}$ & \underline{54.8}$_{\pm0.9}$ & \underline{29.1}$_{\pm0.3}$ & 38.4$_{\pm1.3}$ & 12.1$_{\pm0.3}$ \\
\emph{w/o IBN} & 75.3$_{\pm0.8}$ & 48.1$_{\pm0.2}$ & 66.2$_{\pm0.7}$ & \underline{33.4}$_{\pm0.3}$ & 53.0$_{\pm0.8}$ & 28.3$_{\pm0.2}$ & \underline{39.3}$_{\pm1.2}$ & 11.8$_{\pm0.2}$ \\
\midrule
\emph{w/ 1Parts} & 77.4$_{\pm0.9}$ & 48.3$_{\pm0.7}$ & 65.7$_{\pm1.9}$ & 31.5$_{\pm0.5}$ & 52.4$_{\pm2.0}$ & 27.2$_{\pm0.9}$ & 36.2$_{\pm0.6}$ & 11.2$_{\pm0.1}$ \\
\emph{w/ 1Parts/2Parts/3Parts} & 75.8$_{\pm0.9}$ & 48.4$_{\pm0.3}$ & 65.4$_{\pm1.0}$ & 31.9$_{\pm0.1}$ & 53.5$_{\pm1.2}$ & 28.6$_{\pm0.4}$ & \bftab{42.6}$_{\pm0.6}$ & \bftab{13.3}$_{\pm0.1}$ \\
    		\bottomrule	
			\end{tabular}
		}
	\end{center}
\vspace{-3ex}
\end{table*}

\subsubsection{Ablation Study on \emph{Backbone}}
Table~\ref{tab:ablation_backbone} reports the ablation results for the \emph{Backbone} module.

\textbf{Higher-resolution Features and Normalization.}
The comparison among the first three rows demonstrates the impact of modifying the last stride to $1$ and integrating IBN into the backbone.
First, reducing the last stride increases the spatial resolution of the feature maps, which helps preserve fine-grained patterns that are crucial for distinguishing visually similar individuals.
Second, replacing BN with IBN further improves robustness to appearance variations (\eg, illumination and environmental changes), which are common in wildlife imagery.
This is particularly relevant to cross-domain evaluation, where environmental and imaging changes often dominate the domain gap.

\textbf{Multi-granularity Architecture.}
The results in the penultimate row confirm the necessity of introducing multi-granularity features (\emph{Default with 1Parts/2Parts} \vs~\emph{1Parts}), aligning with our revisiting observations on MGN.
This suggests that simultaneously learning coarse and fine representations can better accommodate viewpoint changes and partial visibility of identity cues.
In other words, multi-granularity learning is useful not merely as an architectural expansion, but because animal identities are often determined by local textures that may only be partially visible.
Although adding a \emph{3Parts} branch can improve performance in certain cases, we omit it in ARBase++ to achieve a better trade-off between accuracy and computational cost.

\begin{table*}[!tbp]
\setlength\tabcolsep{8pt} 
\caption{
Ablation study on \emph{Head}.
\emph{R1} denotes \emph{Rank-1 Accuracy}, and \emph{mAP} denotes \emph{mean Average Precision}.
The best results are highlighted in \textbf{bold}, and the second-best results are marked with \underline{underline}.
}
	\label{tab:ablation_head}
	\begin{center}
		\resizebox{0.95\linewidth}{!}{%
			\begin{tabular}{>{\centering\arraybackslash}p{4cm}|cc|cc|cc|cc}
    		\toprule
    		\multirow{2}{*}{\tabincell{c}{Settings}} & \multicolumn{2}{c|}{HyenaID} & \multicolumn{2}{c|}{WhaleSharkID} & \multicolumn{2}{c|}{\tabincell{c}{LeopardID\\$\rightarrow$HyenaID}} & \multicolumn{2}{c}{\tabincell{c}{SeaTurtleID\\$\rightarrow$WhaleSharkID}} \\
    		& R1 & mAP & R1 & mAP & R1 & mAP & R1 & mAP \\
            \midrule
\emph{Default} & \bftab{79.4}$_{\pm0.6}$ & \bftab{51.6}$_{\pm0.3}$ & \underline{66.5}$_{\pm0.5}$ & \underline{33.9}$_{\pm0.1}$ & \underline{55.6}$_{\pm0.6}$ & \underline{29.9}$_{\pm0.6}$ & \underline{38.8}$_{\pm1.8}$ & \underline{12.5}$_{\pm0.5}$ \\
\midrule
\emph{w/o BNNeck} & 76.5$_{\pm0.4}$ & 48.1$_{\pm0.6}$ & 60.3$_{\pm0.8}$ & 28.5$_{\pm0.4}$ & 49.5$_{\pm0.7}$ & 26.7$_{\pm0.1}$ & 33.8$_{\pm1.2}$ & 10.8$_{\pm0.3}$ \\
\midrule
\emph{w/ Global Average Pool} & 72.7$_{\pm0.7}$ & 43.7$_{\pm0.4}$ & 64.4$_{\pm0.1}$ & 30.4$_{\pm0.2}$ & 49.7$_{\pm1.1}$ & 26.9$_{\pm0.4}$ & \bftab{41.8}$_{\pm0.3}$ & \bftab{13.7}$_{\pm0.1}$ \\
\emph{w/ Global Max Pool} & \underline{77.9}$_{\pm1.3}$ & \underline{51.5}$_{\pm0.4}$ & \bftab{66.6}$_{\pm0.4}$ & \bftab{34.0}$_{\pm0.5}$ & \bftab{56.1}$_{\pm0.6}$ & \bftab{30.0}$_{\pm0.3}$ & 38.0$_{\pm0.6}$ & 11.9$_{\pm0.2}$ \\
    		\bottomrule	
			\end{tabular}
		}
	\end{center}
\end{table*}
\begin{table*}[!tbp]
\setlength\tabcolsep{8pt} 
\caption{
Ablation study on \emph{Loss} and \emph{Training/Testing}.
\emph{R1} denotes \emph{Rank-1 Accuracy}, and \emph{mAP} denotes \emph{mean Average Precision}.
The best results are highlighted in \textbf{bold}, and the second-best results are marked with \underline{underline}.
}
	\label{tab:ablation_loss_training_testing}
	\begin{center}
		\resizebox{0.95\linewidth}{!}{%
			\begin{tabular}{>{\centering\arraybackslash}p{4cm}|cc|cc|cc|cc}
    		\toprule
    		\multirow{2}{*}{\tabincell{c}{Settings}} & \multicolumn{2}{c|}{HyenaID} & \multicolumn{2}{c|}{WhaleSharkID} & \multicolumn{2}{c|}{\tabincell{c}{LeopardID\\$\rightarrow$HyenaID}} & \multicolumn{2}{c}{\tabincell{c}{SeaTurtleID\\$\rightarrow$WhaleSharkID}} \\
    		& R1 & mAP & R1 & mAP & R1 & mAP & R1 & mAP \\
            \midrule
\emph{Default} & \bftab{79.4}$_{\pm0.6}$ & \bftab{51.6}$_{\pm0.3}$ & 66.5$_{\pm0.5}$ & \bftab{33.9}$_{\pm0.1}$ & \underline{55.6}$_{\pm0.6}$ & \underline{29.9}$_{\pm0.6}$ & \underline{38.8}$_{\pm1.8}$ & \bftab{12.5}$_{\pm0.5}$ \\
\midrule
\emph{w/o Label Smoothing} & \underline{79.1}$_{\pm1.1}$ & \underline{51.4}$_{\pm0.3}$ & \underline{66.8}$_{\pm0.4}$ & \underline{33.8}$_{\pm0.2}$ & 54.5$_{\pm0.6}$ & 29.3$_{\pm0.1}$ & \bftab{39.3}$_{\pm1.2}$ & \underline{12.4}$_{\pm0.2}$ \\
\emph{w/o Cosine Annealing} & 77.0$_{\pm0.6}$ & 50.3$_{\pm0.5}$ & \bftab{67.3}$_{\pm0.4}$ & 33.7$_{\pm0.2}$ & \bftab{56.8}$_{\pm0.4}$ & \bftab{30.5}$_{\pm0.6}$ & 38.2$_{\pm1.4}$ & 12.1$_{\pm0.2}$ \\
    		\bottomrule	
			\end{tabular}
		}
	\end{center}
\vspace{-3ex}
\end{table*}

\subsubsection{Ablation Study on \emph{Head}}
Table~\ref{tab:ablation_head} presents the ablation results for the \emph{Head} module.

\textbf{Effectiveness of BNNeck.}
We first investigate BNNeck, which brings substantial improvements.
This is consistent with its role in decoupling the metric-learning objective from the classification objective: the pre-BN embeddings better preserve distance structure for retrieval, while the post-BN features stabilize optimization for identity classification.
The stable gains of BNNeck indicate that this metric/classification decoupling remains important when transferring Re-ID learning objectives from humans to animals.

\textbf{Global Pooling Strategy.}
We further study spatial aggregation by comparing \emph{Global Average Pooling} (GAP) and \emph{Global Max Pooling} (GMP).
While GAP is widely used in person Re-ID, GMP tends to emphasize the most discriminative local responses, which can be particularly helpful when background clutter or occlusion is present.
As reflected in the last two rows, GMP often yields stronger results than GAP, and their combination adopted in ARBase++ provides further gains, indicating that complementary pooling statistics are beneficial for animal Re-ID.

\subsubsection{Ablation Study on \emph{Loss} and \emph{Training/Testing}}
Table~\ref{tab:ablation_loss_training_testing} reports the ablation results for the \emph{Loss} and \emph{Training/Testing} modules.
We focus on two designs: \emph{Label Smoothing} and \emph{Cosine Annealing}.

\textbf{Label Smoothing.}
Label smoothing reduces over-confidence in identity classification, which is particularly useful when the number of training samples per identity is limited and intra-class appearance variations are large.
Our results show that it brings consistent improvements, indicating that alleviating overfitting remains important for animal Re-ID.

\textbf{Cosine Annealing.}
Cosine annealing provides a smooth learning-rate decay schedule and improves optimization stability.
As shown in Table~\ref{tab:ablation_loss_training_testing}, it also yields consistent gains on animal benchmarks, supporting its adoption as a default training strategy in ARBase++.

\subsection{Discussion}

\subsubsection{Model Complexity}
\label{sec:complexity}
Table~\ref{tab:model_complexity} compares ARBase++ with representative baselines in terms of parameter count and FLOPs.
Without the multi-granularity architecture, ARBase++ has a model complexity comparable to BoT/AGW/SBS.
When multi-granularity is enabled, ARBase++ remains more efficient than MGN and our previous ARBase: we remove the \emph{3Parts} branch and adopt a lighter two-branch design.
Notably, even without multi-granularity, ARBase++ still clearly outperforms the representative baselines (including MGN and ARBase), as shown in Table~\ref{tab:ablation_backbone}.
This suggests that the improvements of ARBase++ are not merely a byproduct of increased capacity, but primarily arise from the carefully selected choices across the pipeline.

\begin{table}[!tbp]
\centering
\setlength\tabcolsep{2pt} 
\caption{
Comparison of model complexity in terms of parameter count and FLOPs.
MA denotes the multi-granularity architecture.
}
	\label{tab:model_complexity}
            \begin{tabularx}{0.95\linewidth}{>{\centering\arraybackslash}X|cc|>{\centering\arraybackslash}X|cc}
                \hline
                Method & Param. &  FLOPs & Method & Param. &  FLOPs \\
                \hline
                BoT~\cite{luo2019strong}    & 23.5M & 18.3G  & SBS~\cite{he2023fastreid}  & 23.6M  & 18.4G \\
                \hline
                AGW~\cite{ye2021deep}    & 23.6M & 18.4G  & MGN~\cite{wang2018learning}  & 68.8M  & 42.0G  \\
                \hline
                \tabincell{c}{ARBase\\(\emph{w/o MA})} & 23.5M & 18.3G &  \tabincell{c}{ARBase\\(\emph{w/ MA})} & 64.6M & 42.0G \\
                \hline
                \tabincell{c}{ARBase++\\(\emph{w/o MA})} & 23.5M & 18.3G &  \tabincell{c}{ARBase++\\(\emph{w/ MA})} & 45.6M & 31.2G \\
                \hline
            \end{tabularx}
\vspace{-3ex}
\end{table}

\subsubsection{Feature Visualization}
\begin{figure}[t]
	\centering
	\includegraphics[width=0.95\linewidth]{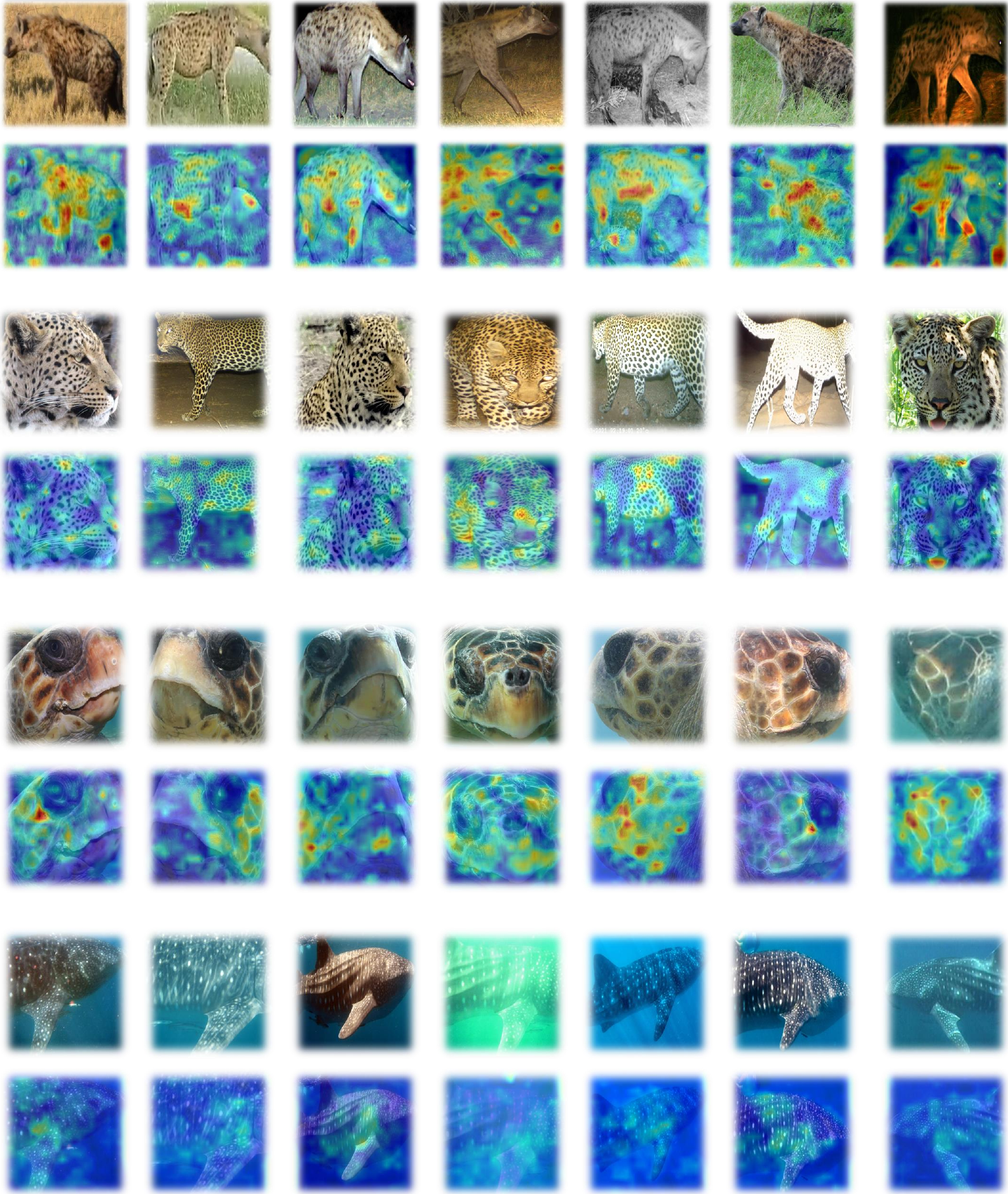}
	\caption{
		Visualization of heatmaps.
		These heatmaps are obtained by applying max pooling along the channel dimension of the features extracted by the backbone.
	}
	\label{fig:visualization}
	\vspace{-3ex}
\end{figure}

In Fig.~\ref{fig:visualization}, we visualize backbone activation heatmaps of ARBase++ trained on each benchmark to reveal which regions contribute most to recognition.
Across species, ARBase++ consistently focuses on regions with distinctive texture patterns (\eg, coat markings, stripe/spot distributions, and head/body textures), rather than relying heavily on background cues.
This is intuitive: many animals exhibit individual-specific textures that serve as stable identity signals, analogous to fingerprints in humans.
Interestingly, this observation is consistent with biological studies that leverage texture and pattern cues for individual identification (\eg, stripe/spot patterns)~\cite{hiby2009tiger}, further supporting texture-centric representations as a sensible inductive bias for animal Re-ID.

\begin{table*}[!tbp]
	\setlength\tabcolsep{8pt} 
	\caption{
		More comparison with existing works.
		\emph{R1} denotes \emph{Rank-1 Accuracy}, and \emph{mAP} denotes \emph{mean Average Precision}.
		Within each group, the best results are highlighted in \textbf{bold}, and the second-best results are marked with \underline{underline}.
	}
	\label{tab:ablation_plain}
	\begin{center}
		\resizebox{0.95\linewidth}{!}{%
			\begin{tabular}{>{\centering\arraybackslash}p{4cm}|c|cc|cc|cc|cc}
				\toprule
				\multirow{2}{*}{\tabincell{c}{Method\\(\emph{Domain Specific})}} & \multirow{2}{*}{\tabincell{c}{Input\\Resolution}}
				& \multicolumn{2}{c|}{HyenaID}
				& \multicolumn{2}{c|}{LeopardID}
				& \multicolumn{2}{c|}{SeaTurtleID}
				& \multicolumn{2}{c}{WhaleSharkID} \\
				& & R1 & mAP & R1 & mAP & R1 & mAP & R1 & mAP \\
				\midrule
				Triplet~\cite{hermans2017defense} & [256, 128] & 51.1$_{\pm2.4}$ & 31.2$_{\pm0.2}$ & 46.2$_{\pm1.0}$ & 24.0$_{\pm0.7}$ & 71.0$_{\pm0.1}$ & 34.5$_{\pm1.0}$ & 34.1$_{\pm0.3}$ & 13.5$_{\pm0.1}$ \\
				ArcFace~\cite{deng2019arcface} & [256, 128] & 49.1$_{\pm1.1}$ & 26.2$_{\pm0.6}$ & 45.2$_{\pm2.0}$ & 21.0$_{\pm0.7}$ & 72.4$_{\pm1.5}$ & 32.4$_{\pm0.6}$ & 42.8$_{\pm0.8}$ & 15.1$_{\pm0.1}$ \\
				Triplet~\cite{hermans2017defense} & [384, 384] & \underline{58.5}$_{\pm1.5}$ & \underline{37.7}$_{\pm0.6}$ & \underline{51.5}$_{\pm2.7}$ & \underline{28.6}$_{\pm1.3}$ & 75.6$_{\pm0.4}$ & \underline{40.1}$_{\pm1.4}$ & 36.9$_{\pm4.2}$ & 15.3$_{\pm2.2}$ \\
				ArcFace~\cite{deng2019arcface} & [384, 384] & 54.8$_{\pm1.4}$ & 29.9$_{\pm0.4}$ & 49.9$_{\pm1.2}$ & 22.0$_{\pm1.0}$ & \underline{77.9}$_{\pm0.7}$ & 34.9$_{\pm0.9}$ & \underline{48.1}$_{\pm0.6}$ & \underline{17.9}$_{\pm0.4}$ \\
				ARBase++(\bftab{Ours}) & [384, 384] & \bftab{79.4}$_{\pm0.6}$ & \bftab{51.6}$_{\pm0.3}$ & \bftab{64.9}$_{\pm1.7}$ & \bftab{37.8}$_{\pm0.6}$ & \bftab{90.3}$_{\pm0.7}$ & \bftab{57.3}$_{\pm0.7}$ & \bftab{66.5}$_{\pm0.5}$ & \bftab{33.9}$_{\pm0.1}$ \\
				\midrule
				\midrule
				\multirow{2}{*}{\tabincell{c}{Method\\(\emph{Cross Domain})}} & \multirow{2}{*}{\tabincell{c}{Input\\Resolution}}
				& \multicolumn{2}{c|}{\tabincell{c}{LeopardID\\$\rightarrow$HyenaID}}
				& \multicolumn{2}{c|}{\tabincell{c}{HyenaID\\$\rightarrow$LeopardID}}
				& \multicolumn{2}{c|}{\tabincell{c}{WhaleSharkID\\$\rightarrow$SeaTurtleID}}
				& \multicolumn{2}{c}{\tabincell{c}{SeaTurtleID\\$\rightarrow$WhaleSharkID}} \\
				& & R1 & mAP & R1 & mAP & R1 & mAP & R1 & mAP \\
				\midrule
				Triplet~\cite{hermans2017defense} & [256, 128] & 38.9$_{\pm2.4}$ & 19.1$_{\pm0.8}$ & 38.5$_{\pm0.3}$ & 13.6$_{\pm0.1}$ & 28.5$_{\pm2.1}$ & 7.3$_{\pm0.2}$ & 23.4$_{\pm0.7}$ & 6.8$_{\pm0.1}$ \\
				ArcFace~\cite{deng2019arcface} & [256, 128] & \underline{39.4}$_{\pm0.6}$ & 17.8$_{\pm0.2}$ & 39.5$_{\pm1.4}$ & 15.0$_{\pm0.8}$ & \underline{34.8}$_{\pm1.4}$ & \underline{9.3}$_{\pm0.3}$ & 23.6$_{\pm0.6}$ & 7.3$_{\pm0.3}$ \\
				Triplet~\cite{hermans2017defense} & [384, 384] & 38.9$_{\pm0.6}$ & \underline{20.0}$_{\pm0.2}$ & 42.2$_{\pm2.0}$ & 15.4$_{\pm0.5}$ & 27.3$_{\pm1.7}$ & 7.3$_{\pm0.4}$ & 23.9$_{\pm0.7}$ & 7.3$_{\pm0.1}$ \\
				ArcFace~\cite{deng2019arcface} & [384, 384] & 38.8$_{\pm1.3}$ & 18.4$_{\pm0.7}$ & \underline{42.3}$_{\pm2.2}$ & \underline{16.5}$_{\pm1.3}$ & 29.9$_{\pm1.0}$ & 8.7$_{\pm0.5}$ & \underline{30.5}$_{\pm1.4}$ & \underline{10.0}$_{\pm0.3}$ \\
				ARBase++(\bftab{Ours}) & [384, 384] & \bftab{55.6}$_{\pm0.6}$ & \bftab{29.9}$_{\pm0.6}$ & \bftab{52.6}$_{\pm0.5}$ & \bftab{21.7}$_{\pm0.2}$ & \bftab{60.9}$_{\pm1.3}$ & \bftab{15.9}$_{\pm0.2}$ & \bftab{38.8}$_{\pm1.8}$ & \bftab{12.5}$_{\pm0.5}$ \\
				\bottomrule	
			\end{tabular}
		}
	\end{center}
	\vspace{-3ex}
\end{table*}

\subsubsection{Discussion on Existing Animal Re-ID Settings}
Animal Re-ID remains relatively under-explored.
Many existing approaches adopt a standard classification backbone trained with either Triplet loss~\cite{hermans2017defense} or ArcFace loss~\cite{deng2019arcface}.
However, as highlighted in person Re-ID studies~\cite{ye2021deep}, this ``plain backbone + loss'' paradigm may be insufficient to capture the full complexity of re-identification, where robustness to viewpoint changes, occlusion, and domain shifts is crucial.

To provide a controlled comparison, we implement a ResNet-50 backbone within our framework and train it with either Triplet loss or ArcFace loss under the \emph{open-set} setting (\ie, models are trained separately on each dataset).
We further evaluate different input resolutions, since resolution/aspect ratio is a critical factor for animal Re-ID (Section~\ref{sec:approach}).
As summarized in Table~\ref{tab:ablation_plain}, these plain baselines are consistently inferior to ARBase++, demonstrating that strong animal Re-ID performance requires a holistic, pipeline-level design rather than simply swapping loss functions.

We also discuss WildlifeDatasets~\cite{vcermak2024wildlifedatasets}, which makes significant efforts to consolidate publicly available animal Re-ID datasets into a unified framework, and we appreciate their contributions.
Their repository further introduces the MegaDescriptor model, which we discuss in relation to our setting.
First, MegaDescriptor is trained on 29 public datasets under a \emph{closed-set} setting, where training identities are observed during training and the training data is large-scale.
In contrast, ARBase++ is trained separately on each dataset under an \emph{open-set} setting, where test identities are disjoint from training identities.
We argue that the open-set setting is both more challenging and more aligned with real-world deployment, as it evaluates the model's ability to generalize to unseen individuals.
More importantly, our primary objective is to revisit person Re-ID techniques in the animal context and identify which designs transfer reliably, under protocols consistent with the person Re-ID literature~\cite{ye2021deep}.

\subsubsection{Discussion on Novelty}
The value of this work lies in three connected aspects: infrastructure, diagnosis, and baseline consolidation.
When we began studying animal Re-ID, we encountered three practical barriers (Section~\ref{sec:approach}):
(1) \emph{lack of a flexible codebase},
(2) \emph{unclear transferability from person Re-ID}, and
(3) \emph{the absence of a strong, broadly applicable baseline}.
To address these, we invested substantial effort into building OpenAnimals, conducting statistically reliable revisiting studies, and developing ARBase++.
We believe these contributions provide actionable infrastructure and empirical guidance for the community, reducing redundant implementation effort and enabling more rigorous and reproducible research on animal Re-ID.

\subsubsection{Discussion on Writing}
The manuscript follows a problem-driven organization rather than the conventional pipeline of a single-method paper.
This organization is inspired by impactful works~\cite{luo2019strong,fan2023opengait} that present strong baselines together with systematic analyses.
Animal Re-ID is an emerging area, and it remains unclear which techniques from person Re-ID generalize across species and domain shifts.
This lack of clarity creates a practical bottleneck for progress and directly motivates the structure of this paper: we first establish reliable infrastructure, then perform controlled revisiting studies, and finally consolidate the transferable insights into a strong baseline.

\subsubsection{Discussion on Limitations}
This study still has several limitations.
First, although we include representative person Re-ID baselines, we do not exhaustively cover all recent Transformer-based or foundation-model-based Re-ID methods.
Second, our cross-domain evaluation focuses on four representative animal benchmarks, which cannot fully capture the diversity of all wildlife species and habitats.
Third, ARBase++ is designed as a strong baseline rather than a dedicated domain generalization method.
These limitations do not undermine the main goal of this work, which is to establish a controlled and reproducible reference for analyzing the transferability of person Re-ID designs to animal Re-ID.
In future work, we plan to integrate large-scale wildlife representation learning and broader cross-species evaluation into OpenAnimals.

\subsubsection{Discussion on Future Work}
Our study takes a meaningful step toward animal re-identification, yet the problem remains far from solved.
We highlight several promising directions for future research:
\begin{enumerate}[label=(\alph*)]
    \item \textbf{Attribute-assisted Animal Re-ID}:
    Semantic attributes (\eg, gender, age, or long-term physical characteristics) can serve as effective auxiliary signals in person Re-ID.
    For animal Re-ID, leveraging stable, long-term attributes may further reduce ambiguity among visually similar individuals, especially in low-data regimes.
    \item \textbf{Video-based Animal Re-ID}:
    Most current animal benchmarks are image-based due to the challenges of data collection and annotation.
    Videos provide richer temporal cues, multi-view observations, and potentially more complete coverage of identity-bearing regions, which may improve robustness under occlusion and viewpoint changes.
    \item \textbf{Generalizable Animal Re-ID}:
    Given the diversity of species, it is valuable to explore unified models that can identify individuals across multiple species.
    With the emergence of large-scale foundation models, an appealing direction is to develop generalizable representations that transfer across species and domains, and to study how such models can be adapted for open-set identification in wildlife scenarios.
\end{enumerate}

%% file: 5_conclusion.tex

\section{Conclusion}
\label{sec:conclusion}

In this work, we tackle the complexities of animal re-identification. Although conceptually related to person re-identification, animal Re-ID poses distinct challenges due to the diversity of species, large variations in appearance, and unconstrained environmental conditions.
To facilitate research in this area, we introduce OpenAnimals, a flexible and extensible codebase tailored for animal Re-ID.
Built on OpenAnimals, we systematically revisit several representative person Re-ID techniques and evaluate their transferability on animal Re-ID benchmarks.
Our study reveals clear generalization gaps of existing designs in the animal context, which motivates ARBase++, a strong and robust baseline consolidated from empirically reliable components.
ARBase++ achieves consistently strong performance across multiple benchmarks, validating the effectiveness of a carefully selected, pipeline-level baseline design.
We hope that OpenAnimals and ARBase++ will serve as reliable infrastructure and strong baselines for future research, enabling more rigorous, reproducible, and accelerated progress in animal re-identification.

%% file: main.bbl
\begin{thebibliography}{10}
\providecommand{\url}[1]{#1}
\csname url@samestyle\endcsname
\providecommand{\newblock}{\relax}
\providecommand{\bibinfo}[2]{#2}
\providecommand{\BIBentrySTDinterwordspacing}{\spaceskip=0pt\relax}
\providecommand{\BIBentryALTinterwordstretchfactor}{4}
\providecommand{\BIBentryALTinterwordspacing}{\spaceskip=\fontdimen2\font plus
\BIBentryALTinterwordstretchfactor\fontdimen3\font minus \fontdimen4\font\relax}
\providecommand{\BIBforeignlanguage}[2]{{%
\expandafter\ifx\csname l@#1\endcsname\relax
\typeout{** WARNING: IEEEtran.bst: No hyphenation pattern has been}%
\typeout{** loaded for the language `#1'. Using the pattern for}%
\typeout{** the default language instead.}%
\else
\language=\csname l@#1\endcsname
\fi
#2}}
\providecommand{\BIBdecl}{\relax}
\BIBdecl

\bibitem{ye2021deep}
M.~Ye, J.~Shen, G.~Lin, T.~Xiang, L.~Shao, and S.~C. Hoi, ``Deep learning for person re-identification: A survey and outlook,'' \emph{TPAMI}, vol.~44, no.~6, pp. 2872--2893, 2021.

\bibitem{papafitsoros2021social}
K.~Papafitsoros, A.~Panagopoulou, and G.~Schofield, ``Social media reveals consistently disproportionate tourism pressure on a threatened marine vertebrate,'' \emph{Animal Conservation}, vol.~24, no.~4, pp. 568--579, 2021.

\bibitem{schofield2022more}
G.~Schofield, K.~Papafitsoros, C.~Chapman, A.~Shah, L.~Westover, L.~C. Dickson, and K.~A. Katselidis, ``More aggressive sea turtles win fights over foraging resources independent of body size and years of presence,'' \emph{Animal Behaviour}, vol. 190, pp. 209--219, 2022.

\bibitem{vidal2021perspectives}
M.~Vidal, N.~Wolf, B.~Rosenberg, B.~P. Harris, and A.~Mathis, ``Perspectives on individual animal identification from biology and computer vision,'' \emph{Integrative and Comparative Biology}, vol.~61, no.~3, pp. 900--916, 2021.

\bibitem{zheng2015scalable}
L.~Zheng, L.~Shen, L.~Tian, S.~Wang, J.~Wang, and Q.~Tian, ``Scalable person re-identification: A benchmark,'' in \emph{ICCV}, 2015, pp. 1116--1124.

\bibitem{wei2018person}
L.~Wei, S.~Zhang, W.~Gao, and Q.~Tian, ``Person transfer gan to bridge domain gap for person re-identification,'' in \emph{CVPR}, 2018, pp. 79--88.

\bibitem{ristani2016performance}
E.~Ristani, F.~Solera, R.~Zou, R.~Cucchiara, and C.~Tomasi, ``Performance measures and a data set for multi-target, multi-camera tracking,'' in \emph{ECCV}.\hskip 1em plus 0.5em minus 0.4em\relax Springer, 2016, pp. 17--35.

\bibitem{zheng2017unlabeled}
Z.~Zheng, L.~Zheng, and Y.~Yang, ``Unlabeled samples generated by gan improve the person re-identification baseline in vitro,'' in \emph{ICCV}, 2017, pp. 3754--3762.

\bibitem{lou2019large}
Y.~Lou, Y.~Bai, J.~Liu, S.~Wang, and L.-Y. Duan, ``A large-scale dataset for vehicle re-identification in the wild,'' in \emph{CVPR}, vol.~10, 2019.

\bibitem{liu2016deep}
X.~Liu, W.~Liu, T.~Mei, and H.~Ma, ``A deep learning-based approach to progressive vehicle re-identification for urban surveillance,'' in \emph{ECCV}, 2016, pp. 869--884.

\bibitem{liu2017provid}
------, ``Provid: Progressive and multimodal vehicle reidentification for large-scale urban surveillance,'' \emph{TMM}, vol.~20, no.~3, pp. 645--658, 2017.

\bibitem{HyenaID}
\url{https://lila.science/datasets/hyena-id-2022/}.

\bibitem{LeopardID}
\url{https://lila.science/datasets/leopard-id-2022/}.

\bibitem{SeaTurtuleID}
L.~Adam, V.~{\v{C}}erm{\'a}k, K.~Papafitsoros, and L.~Picek, ``Seaturtleid2022: A long-span dataset for reliable sea turtle re-identification,'' in \emph{WACV}, 2024, pp. 7146--7156.

\bibitem{WhaleSharkID}
J.~Holmberg, B.~Norman, and Z.~Arzoumanian, ``Estimating population size, structure, and residency time for whale sharks rhincodon typus through collaborative photo-identification,'' \emph{Endangered Species Research}, vol.~7, no.~1, pp. 39--53, 2009.

\bibitem{luo2019strong}
H.~Luo, W.~Jiang, Y.~Gu, F.~Liu, X.~Liao, S.~Lai, and J.~Gu, ``A strong baseline and batch normalization neck for deep person re-identification,'' \emph{TMM}, vol.~22, no.~10, pp. 2597--2609, 2019.

\bibitem{he2023fastreid}
L.~He, X.~Liao, W.~Liu, X.~Liu, P.~Cheng, and T.~Mei, ``Fastreid: A pytorch toolbox for general instance re-identification,'' in \emph{ACM MM}, 2023, pp. 9664--9667.

\bibitem{wang2018learning}
G.~Wang, Y.~Yuan, X.~Chen, J.~Li, and X.~Zhou, ``Learning discriminative features with multiple granularities for person re-identification,'' in \emph{ACM MM}, 2018, pp. 274--282.

\bibitem{hou2025openanimals}
S.~Hou, P.~Huang, Z.~Wang, Y.~Liu, Z.~Li, M.~Zhang, and Y.~Huang, ``Open{A}nimals: Revisiting person re-identification for animals towards better generalization,'' in \emph{ICCV}, 2025, pp. 14\,369--14\,379.

\bibitem{zheng2017person}
L.~Zheng, H.~Zhang, S.~Sun, M.~Chandraker, Y.~Yang, and Q.~Tian, ``Person re-identification in the wild,'' in \emph{CVPR}, 2017, pp. 1367--1376.

\bibitem{wang2016joint}
F.~Wang, W.~Zuo, L.~Lin, D.~Zhang, and L.~Zhang, ``Joint learning of single-image and cross-image representations for person re-identification,'' in \emph{CVPR}, 2016, pp. 1288--1296.

\bibitem{qian2017multi}
X.~Qian, Y.~Fu, Y.-G. Jiang, T.~Xiang, and X.~Xue, ``Multi-scale deep learning architectures for person re-identification,'' in \emph{ICCV}, 2017, pp. 5399--5408.

\bibitem{guo2019beyond}
J.~Guo, Y.~Yuan, L.~Huang, C.~Zhang, J.-G. Yao, and K.~Han, ``Beyond human parts: Dual part-aligned representations for person re-identification,'' in \emph{ICCV}, 2019, pp. 3642--3651.

\bibitem{su2017pose}
C.~Su, J.~Li, S.~Zhang, J.~Xing, W.~Gao, and Q.~Tian, ``Pose-driven deep convolutional model for person re-identification,'' in \emph{ICCV}, 2017, pp. 3960--3969.

\bibitem{sun2018beyond}
Y.~Sun, L.~Zheng, Y.~Yang, Q.~Tian, and S.~Wang, ``Beyond part models: Person retrieval with refined part pooling (and a strong convolutional baseline),'' in \emph{ECCV}, 2018, pp. 480--496.

\bibitem{liu2019view}
F.~Liu and L.~Zhang, ``View confusion feature learning for person re-identification,'' in \emph{ICCV}, 2019, pp. 6639--6648.

\bibitem{su2016deep}
C.~Su, S.~Zhang, J.~Xing, W.~Gao, and Q.~Tian, ``Deep attributes driven multi-camera person re-identification,'' in \emph{ECCV}.\hskip 1em plus 0.5em minus 0.4em\relax Springer, 2016, pp. 475--491.

\bibitem{lin2019improving}
Y.~Lin, L.~Zheng, Z.~Zheng, Y.~Wu, Z.~Hu, C.~Yan, and Y.~Yang, ``Improving person re-identification by attribute and identity learning,'' \emph{Pattern recognition}, vol.~95, pp. 151--161, 2019.

\bibitem{tay2019aanet}
C.-P. Tay, S.~Roy, and K.-H. Yap, ``Aanet: Attribute attention network for person re-identifications,'' in \emph{CVPR}, 2019, pp. 7134--7143.

\bibitem{liu2018pose}
J.~Liu, B.~Ni, Y.~Yan, P.~Zhou, S.~Cheng, and J.~Hu, ``Pose transferrable person re-identification,'' in \emph{CVPR}, 2018, pp. 4099--4108.

\bibitem{qian2018pose}
X.~Qian, Y.~Fu, T.~Xiang, W.~Wang, J.~Qiu, Y.~Wu, Y.-G. Jiang, and X.~Xue, ``Pose-normalized image generation for person re-identification,'' in \emph{ECCV}, 2018, pp. 650--667.

\bibitem{zhong2018camera}
Z.~Zhong, L.~Zheng, Z.~Zheng, S.~Li, and Y.~Yang, ``Camera style adaptation for person re-identification,'' in \emph{CVPR}, 2018, pp. 5157--5166.

\bibitem{zheng2019joint}
Z.~Zheng, X.~Yang, Z.~Yu, L.~Zheng, Y.~Yang, and J.~Kautz, ``Joint discriminative and generative learning for person re-identification,'' in \emph{CVPR}, 2019, pp. 2138--2147.

\bibitem{zang2022multidirection}
X.~Zang, G.~Li, and W.~Gao, ``Multidirection and multiscale pyramid in transformer for video-based pedestrian retrieval,'' \emph{IEEE Transactions on Industrial Informatics}, vol.~18, no.~12, pp. 8776--8785, 2022.

\bibitem{gu2020appearance}
X.~Gu, H.~Chang, B.~Ma, H.~Zhang, and X.~Chen, ``Appearance-preserving 3d convolution for video-based person re-identification,'' in \emph{ECCV}.\hskip 1em plus 0.5em minus 0.4em\relax Springer, 2020, pp. 228--243.

\bibitem{hou2021bicnet}
R.~Hou, H.~Chang, B.~Ma, R.~Huang, and S.~Shan, ``Bicnet-tks: Learning efficient spatial-temporal representation for video person re-identification,'' in \emph{CVPR}, 2021, pp. 2014--2023.

\bibitem{wang2021pyramid}
Y.~Wang, P.~Zhang, S.~Gao, X.~Geng, H.~Lu, and D.~Wang, ``Pyramid spatial-temporal aggregation for video-based person re-identification,'' in \emph{ICCV}, 2021, pp. 12\,026--12\,035.

\bibitem{li2018diversity}
S.~Li, S.~Bak, P.~Carr, and X.~Wang, ``Diversity regularized spatiotemporal attention for video-based person re-identification,'' in \emph{CVPR}, 2018, pp. 369--378.

\bibitem{subramaniam2019co}
A.~Subramaniam, A.~Nambiar, and A.~Mittal, ``Co-segmentation inspired attention networks for video-based person re-identification,'' in \emph{ICCV}, 2019, pp. 562--572.

\bibitem{fu2019sta}
Y.~Fu, X.~Wang, Y.~Wei, and T.~Huang, ``Sta: Spatial-temporal attention for large-scale video-based person re-identification,'' in \emph{AAAI}, vol.~33, no.~01, 2019, pp. 8287--8294.

\bibitem{li2019global}
J.~Li, J.~Wang, Q.~Tian, W.~Gao, and S.~Zhang, ``Global-local temporal representations for video person re-identification,'' in \emph{ICCV}, 2019, pp. 3958--3967.

\bibitem{qin2024noisy}
Y.~Qin, Y.~Chen, D.~Peng, X.~Peng, J.~T. Zhou, and P.~Hu, ``Noisy-correspondence learning for text-to-image person re-identification,'' in \emph{CVPR}, 2024, pp. 27\,197--27\,206.

\bibitem{zuo2024ufinebench}
J.~Zuo, H.~Zhou, Y.~Nie, F.~Zhang, T.~Guo, N.~Sang, Y.~Wang, and C.~Gao, ``Ufinebench: Towards text-based person retrieval with ultra-fine granularity,'' in \emph{CVPR}, 2024, pp. 22\,010--22\,019.

\bibitem{guo2024lidar}
W.~Guo, Z.~Pan, Y.~Liang, Z.~Xi, Z.~Zhong, J.~Feng, and J.~Zhou, ``Lidar-based person re-identification,'' in \emph{CVPR}, 2024, pp. 17\,437--17\,447.

\bibitem{ren2024implicit}
K.~Ren and L.~Zhang, ``Implicit discriminative knowledge learning for visible-infrared person re-identification,'' in \emph{CVPR}, 2024, pp. 393--402.

\bibitem{cui2024learning}
Z.~Cui, J.~Zhou, X.~Wang, M.~Zhu, and Y.~Peng, ``Learning continual compatible representation for re-indexing free lifelong person re-identification,'' in \emph{CVPR}, 2024, pp. 16\,614--16\,623.

\bibitem{xu2024distribution}
K.~Xu, X.~Zou, Y.~Peng, and J.~Zhou, ``Distribution-aware knowledge prototyping for non-exemplar lifelong person re-identification,'' in \emph{CVPR}, 2024, pp. 16\,604--16\,613.

\bibitem{lowe2004distinctive}
D.~G. Lowe, ``Distinctive image features from scale-invariant keypoints,'' \emph{IJCV}, vol.~60, pp. 91--110, 2004.

\bibitem{bay2006surf}
H.~Bay, T.~Tuytelaars, and L.~Van~Gool, ``Surf: Speeded up robust features,'' in \emph{ECCV}.\hskip 1em plus 0.5em minus 0.4em\relax Springer, 2006, pp. 404--417.

\bibitem{bolger2012computer}
D.~T. Bolger, T.~A. Morrison, B.~Vance, D.~Lee, and H.~Farid, ``A computer-assisted system for photographic mark--recapture analysis,'' \emph{Methods in Ecology and Evolution}, vol.~3, no.~5, pp. 813--822, 2012.

\bibitem{crall2013hotspotter}
J.~P. Crall, C.~V. Stewart, T.~Y. Berger-Wolf, D.~I. Rubenstein, and S.~R. Sundaresan, ``Hotspotter patterned species instance recognition,'' in \emph{WACV}, 2013, pp. 230--237.

\bibitem{krizhevsky2012imagenet}
A.~Krizhevsky, I.~Sutskever, and G.~E. Hinton, ``Imagenet classification with deep convolutional neural networks,'' \emph{NeurIPS}, vol.~25, 2012.

\bibitem{he2016deep}
K.~He, X.~Zhang, S.~Ren, and J.~Sun, ``Deep residual learning for image recognition,'' in \emph{CVPR}, 2016, pp. 770--778.

\bibitem{hermans2017defense}
A.~Hermans, L.~Beyer, and B.~Leibe, ``In defense of the triplet loss for person re-identification,'' \emph{arXiv preprint arXiv:1703.07737}, 2017.

\bibitem{deng2019arcface}
J.~Deng, J.~Guo, N.~Xue, and S.~Zafeiriou, ``Arcface: Additive angular margin loss for deep face recognition,'' in \emph{CVPR}, 2019, pp. 4690--4699.

\bibitem{vcermak2024wildlifedatasets}
V.~{\v{C}}erm{\'a}k, L.~Picek, L.~Adam, and K.~Papafitsoros, ``Wildlifedatasets: An open-source toolkit for animal re-identification,'' in \emph{WACV}, 2024, pp. 5953--5963.

\bibitem{ATRW}
S.~Li, J.~Li, H.~Tang, R.~Qian, and W.~Lin, ``Atrw: A benchmark for amur tiger re-identification in the wild,'' in \emph{ACM MM}, 2020, pp. 2590--2598.

\bibitem{radford2021learning}
A.~Radford, J.~W. Kim, C.~Hallacy, A.~Ramesh, G.~Goh, S.~Agarwal, G.~Sastry, A.~Askell, P.~Mishkin, J.~Clark \emph{et~al.}, ``Learning transferable visual models from natural language supervision,'' in \emph{ICML}, 2021, pp. 8748--8763.

\bibitem{oquab2023dinov2}
M.~Oquab, T.~Darcet, T.~Moutakanni, H.~Vo, M.~Szafraniec, V.~Khalidov, P.~Fernandez, D.~Haziza, F.~Massa, A.~El-Nouby \emph{et~al.}, ``Dinov2: Learning robust visual features without supervision,'' \emph{arXiv preprint arXiv:2304.07193}, 2023.

\bibitem{jiao2023toward}
B.~Jiao, L.~Liu, L.~Gao, R.~Wu, G.~Lin, P.~Wang, and Y.~Zhang, ``Toward re-identifying any animal,'' \emph{NeurIPS}, vol.~36, pp. 40\,042--40\,053, 2023.

\bibitem{fan2023opengait}
C.~Fan, J.~Liang, C.~Shen, S.~Hou, Y.~Huang, and S.~Yu, ``Opengait: Revisiting gait recognition towards better practicality,'' in \emph{CVPR}, 2023, pp. 9707--9716.

\bibitem{pan2018two}
X.~Pan, P.~Luo, J.~Shi, and X.~Tang, ``Two at once: Enhancing learning and generalization capacities via ibn-net,'' in \emph{ECCV}, 2018, pp. 464--479.

\bibitem{hiby2009tiger}
L.~Hiby, P.~Lovell, N.~Patil, N.~S. Kumar, A.~M. Gopalaswamy, and K.~U. Karanth, ``A tiger cannot change its stripes: using a three-dimensional model to match images of living tigers and tiger skins,'' \emph{Biology letters}, vol.~5, no.~3, pp. 383--386, 2009.

\end{thebibliography}
